\documentclass{article}
\usepackage{iclr2027_conference,times}

\usepackage{amsmath,amsfonts,bm}

\def\eqref#1{equation~\ref{#1}}

\def\1{\bm{1}}

\DeclareMathAlphabet{\mathsfit}{\encodingdefault}{\sfdefault}{m}{sl}
\SetMathAlphabet{\mathsfit}{bold}{\encodingdefault}{\sfdefault}{bx}{n}

\usepackage[utf8]{inputenc}
\usepackage[T1]{fontenc}
\usepackage{microtype}
\usepackage{amsmath,amssymb,mathtools}
\usepackage{booktabs}
\usepackage{multirow}
\usepackage{graphicx}
\usepackage{subcaption}
\usepackage{xcolor}
\usepackage{hyperref}
\usepackage{url}
\usepackage{cleveref}
\usepackage{enumitem}
\usepackage{todonotes}
\usepackage{algorithm}
\usepackage{algorithmic}
\usepackage{placeins}
\usepackage{needspace}

\usepackage{tikz}
\usetikzlibrary{arrows.meta,positioning,calc}

\definecolor{posblue}{RGB}{38,160,205}
\definecolor{negorange}{RGB}{241,112,53}
\definecolor{darkline}{RGB}{18,52,68}
\definecolor{lightarrow}{RGB}{224,238,244}

\usepackage{amsthm}

\newtheorem{proposition}{Proposition}[section]
\newcommand{\relu}{\operatorname{ReLU}}
\newcommand{\TopK}{\operatorname{TopK}}

\newcommand{\Exact}{I}

\usepackage{xcolor}
\newcommand{\rev}[1]{{#1}}

\title{Linear Indexer:
Understanding and \\Accelerating DeepSeek Sparse Attention}

\author{
Wangyun Gu$^{1}$, Fangyun Zhou$^{1}$, Zhen Huang$^{2}$,
Jintao Meng$^{3}$, Minwen Deng$^{1}$\thanks{Corresponding author.} \\
$^{1}$Tencent \qquad
$^{2}$Tongji University \\
$^{3}$Shenzhen Institutes of Advanced Technology,
CAS\\
\texttt{\{wangyungu,fangyunzhou,danierdeng\}@tencent.com} \\
\texttt{zhenhuang@tongji.edu.cn, jt.meng@siat.ac.cn}
}
\iclrfinalcopy

\begin{document}
\maketitle
\begingroup
\renewcommand{\thefootnote}{}
\footnotetext{\textbf{Code:}
\url{https://github.com/Tencent-AIPD/linear_indexer}}
\endgroup
\begin{abstract}
DeepSeek's Lightning Indexer scores every query against all visible
keys, incurring quadratic prefill cost. In our DeepSeek-V4-Flash
profile at 256K context, it accounts for $33.3\%$ of prefill GPU
busy time. Surprisingly, we find that removing its head-wise
ReLUs largely preserves retrieval. This observation yields
\emph{Linear Indexer}, a training-free method that folds the
64 weighted query heads exactly into one before the global scan,
reducing 64 query--key dot products per key to one. The resulting
linear score directly selects keys for attention; for higher
retrieval recall, the original scorer can rerank an enlarged
linear shortlist. Our analysis links the high recall to learned
coupling between stable query--key signs and head weights,
a pattern observed across domains, context lengths, checkpoints,
and Indexer architectures. On V4-Flash, Linear Indexer maintains
performance comparable to the original model on LongBench-v2
and RULER at context lengths up to 256K. At 256K on NVIDIA
H20 GPUs, direct mode achieves a $10.4\times$ indexer speedup
and a $1.39\times$ speedup in end-to-end prefill time to first token (TTFT). \rev{On DeepSeek-V3.2 at 128K, direct mode achieves a $1.73\times$ TTFT speedup while retaining comparable quality and outperforming HISA and MISA in both quality and latency.}
\end{abstract}


\section{Introduction}
\label{sec:introduction}

Self-attention~\citep{vaswani2017attention} is a core component of modern Transformers, but its quadratic cost makes long-context inference expensive. Sparse attention alleviates this bottleneck by attending only to a small subset of important tokens. DeepSeek Sparse Attention (DSA)~\citep{deepseek2025v32} uses a learned \emph{Lightning Indexer}, a lightweight 64-head ReLU scorer that ranks candidate tokens and selects the Top-$K$. However, because the Indexer still scans the full visible context for every query, its cost grows with context length and becomes a substantial cost during long-context prefill.

Existing efforts reduce this cost by shrinking Indexer computation along architectural axes. In frontier models, DeepSeek-V4~\citep{deepseek2026v4} introduces Compressed Sparse Attention (CSA), which uses roughly $4\times$ fewer indexed keys, while GLM-5~\citep{glm52026} and Hy4-preview~\citep{tencent2026hy4} share one Indexer across four layers via IndexCache reuse~\citep{indexcache2026}. Recent methods explore complementary axes: HISA~\citep{hisa2026} hierarchically prunes the key space, MISA~\citep{misa2026} routes only 8 of the 64 Indexer heads, PIVOT~\citep{pivot2026} reduces redundant computation across queries, and LongCat Sparse Attention~\citep{longcat2026} combines reductions along multiple dimensions. DeepSeek-V4.1~\citep{deepseekai2026deepseekv41flash} further introduces CSA2, combining cross-layer key and index reuse with hierarchical candidate restriction. \rev{Qwen3.8-Flash-Next's Qwen Sparse Attention (QSA)~\citep{qwen2026qsa} uses a four-head Indexer over four-token blocks, retaining head-wise ReLU scoring without query-dependent head weights.} Despite their different mechanisms, these approaches reduce indexer computation along existing key, head, query, or layer dimensions, but leave the algebraic form of the original head-wise nonlinear scorer unchanged. This leaves potential redundancy within the scoring function itself unexplored. Surprisingly, we find that removing the head-wise ReLU largely preserves retrieval.

\begin{figure*}[t]
    \centering
    \begin{subfigure}[c]{0.38\textwidth}
    \vspace{0pt}
        \centering
        \includegraphics[width=\linewidth]{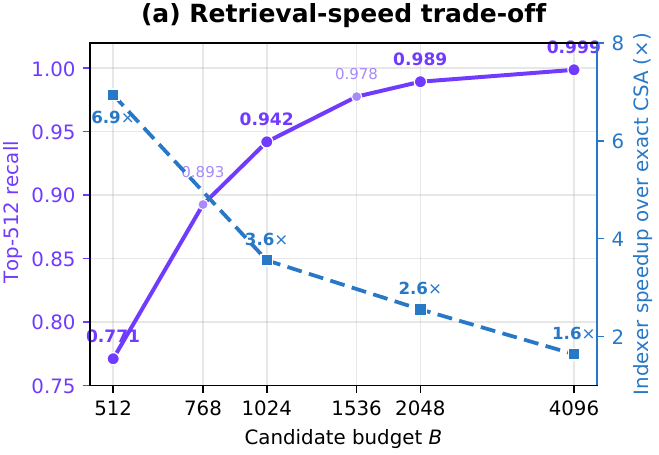}
        \label{fig:overview-recall}
    \end{subfigure}
    \hfill
    \begin{subfigure}[c]{0.60\textwidth}
    \vspace{0pt}
        \centering
        \includegraphics[width=\linewidth,trim={0 200pt 0 0},
        clip]{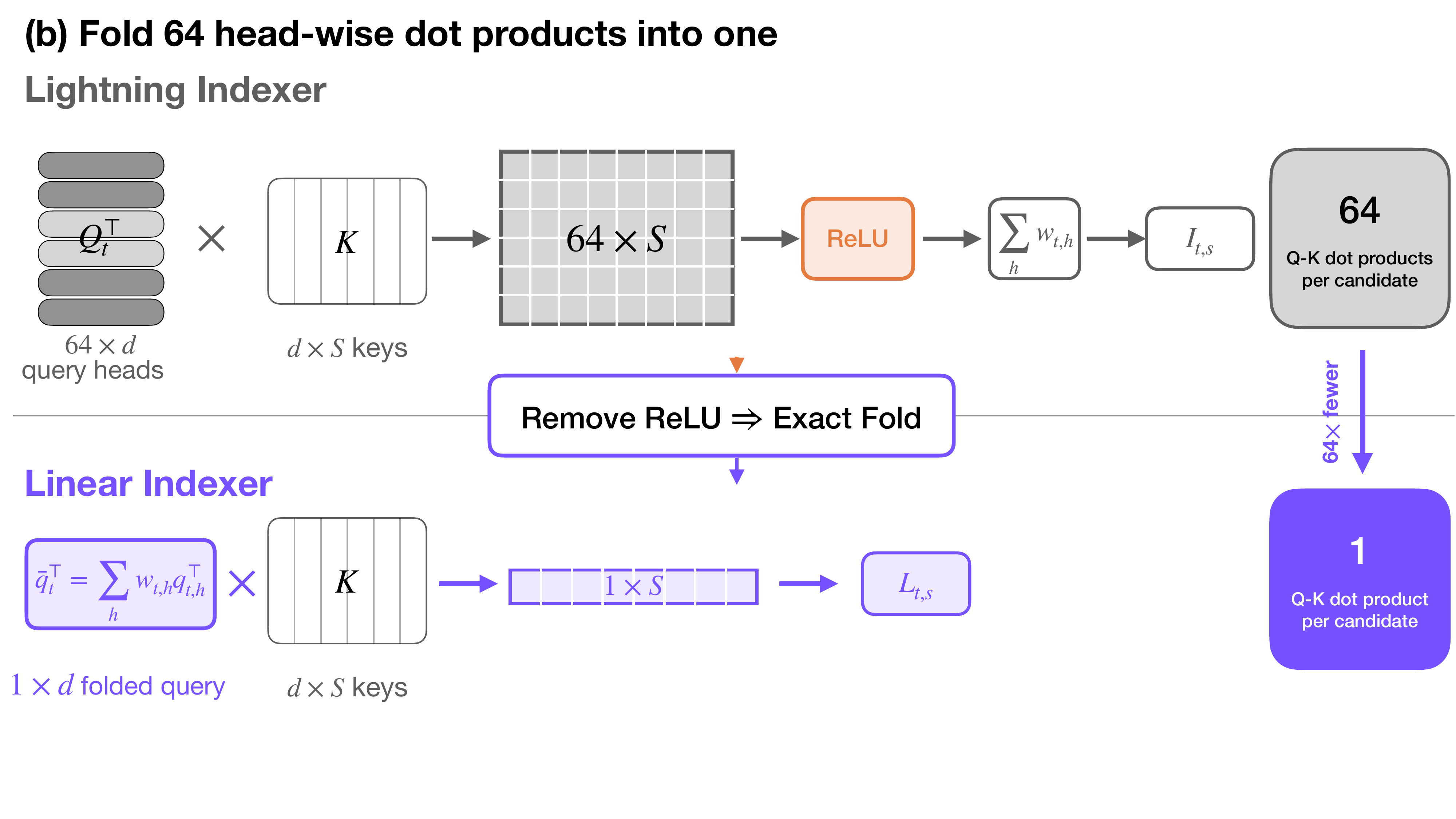}
        \label{fig:overview-linear}
    \end{subfigure}

    \caption{
\textbf{The Linear Indexer preserves retrieval while accelerating the
global scan.}
\textbf{(a)} On a six-prompt 64K pilot, increasing $B$ from $512$ to
$2048$ raises Top-$512$ recall from $77.1\%$ to $98.9\%$; at 64K on one
H20, the indexer speedups over exact CSA are $6.9\times$ and
$2.6\times$.
\textbf{(b)} Removing the head-wise ReLUs makes the score linear in the
key, allowing the 64 weighted query heads to be folded before the global
scan and reducing 64 query--key dot products per candidate to one.
}
    \label{fig:overview}
\end{figure*}

Figure~\ref{fig:overview} illustrates the central observation. On a six-prompt 64K pilot, the linear score directly recovers $77.1\%$ of the original Top-$512$ selections, and increasing the proposal budget to $B=2048$ raises the recall to $98.9\%$. This observation matters because the indexer score itself is not
consumed by the main attention operator; only the induced retrieval
decision matters. 

As shown in Fig~\ref{fig:overview}(b), removing the head-wise ReLUs makes
the score linear in the key. The weighted query heads can be reassociated exactly:
$
\sum_{h=1}^{64} w_{t,h}(q_{t,h}^{\top}k_s)
=
(\sum_{h=1}^{64} w_{t,h}q_{t,h})^{\top}k_s.
$
Thus, the weighted query heads can be combined before the global key scan,
reducing the scan from 64 head-wise query--key dot products per candidate
to a single dot product.

We exploit this retrieval redundancy with the \textbf{training-free}
\emph{Linear Indexer}. In its simplest form, it directly returns the linear Top-$K$ ($B=K$). For higher retrieval recall, it can instead retrieve $B>K$ candidates and apply the original 64-head ReLU scorer only to this shortlist before final Top-$K$ selection. Fig.~\ref{fig:overview}(a) also shows that, at 64K context, the $B=512$ and $B=2048$ settings achieve
$6.9\times$ and $2.6\times$ Indexer speedups over exact CSA, respectively.

Why does such a simple linear score preserve retrieval so well? A symmetric toy model provides a partial explanation: even without learned structure, the ReLU score naturally favors its signed linear component. Beyond this toy model, many heads in trained Indexers exhibit
sign-stable query--key products, while their learned weights
tend to have the opposite sign. Removing ReLU
introduces score errors mainly through predominantly negative heads, but these error terms tend to rank keys similarly to the positive-head
contributions rather than act as random ranking noise. Randomizing the head--weight pairing largely destroys this behavior. These patterns persist across domains, context lengths, and checkpoints,
and span token-level DSA, compressed CSA, and hierarchical CSA2, despite
differences in layer/head counts, Top-$K$ budgets, key compression, and
cross-layer reuse.

Beyond its inference benefits, our findings also
motivate training future sparse-attention indexers directly
with the folded linear score. The same factorization reduces
query--key scoring arithmetic in both forward and backward
passes, offering a route to lower indexer training cost on
long sequences. We focus here on training-free inference
acceleration and leave native training to future work.

\paragraph{Contributions.}
(i) We uncover strong \emph{linear retrieval redundancy} in trained
Lightning Indexers: removing the head-wise ReLUs preserves much
of the original Top-$K$ set and enables high-recall linear
proposals without retraining. \rev{We further observe high-recall linear retrieval in QSA. }
(ii) We explain this behavior through a symmetric toy model and learned
head--weight structure, which persists across domains, context lengths,
checkpoints, and three distinct Indexer designs: token-level DSA, compressed CSA, and
hierarchical CSA2. 
(iii) We introduce the training-free \emph{Linear Indexer},
with direct and refined retrieval modes, achieving a stronger
retrieval--compute tradeoff. \rev{On V4-Flash, it maintains comparable
downstream quality through 256K and achieves} speedups of up to
$10.4\times$ for the indexer and $1.39\times$ \rev{for TTFT. On V3.2 at 128K, direct mode achieves a
$1.73\times$ TTFT speedup with downstream quality comparable
to Exact DSA.}


\vspace{-5pt}
\section{Preliminaries}
\label{sec:preliminaries}
\vspace{-5pt}

\paragraph{DeepSeek sparse attention.}
DeepSeek-V3.2~\citep{deepseek2025v32} applies the Lightning Indexer to token-level key--value entries and selects $K=2048$ tokens. DeepSeek-V4-Flash~\citep{deepseek2026v4} instead uses CSA, which forms one indexed entry for every four tokens and selects $K=512$ entries, alongside separate sliding window and sink paths. DeepSeek-V4.1-Flash~\citep{deepseekai2026deepseekv41flash} further introduces CSA2, which uses a 32-head
Top-$512$ Indexer and combines cross-layer KV and index reuse with
hierarchical candidate restriction for later reindexing.

\paragraph{Lightning Indexer.}
For query $t$, candidate $s$, and head $h$, let
$q_{t,h},k_s\in\mathbb{R}^{d}$ and let $w_{t,h}$ be a query-dependent
head weight, with $H=64$ and $d=128$ in DSA and CSA.
The Lightning Indexer scores and selects candidates as
\begin{equation}
\Exact_{t,s}
=
\sum_{h=1}^{H} w_{t,h}\relu(q_{t,h}^{\top}k_s),
\qquad
\mathcal{T}_t
=
\TopK_s\!\left(\Exact_{t,s}\right).
\label{eq:exact}
\end{equation}

Let $S$ denote the number of indexed keys visible to a query. The Lightning Indexer costs $O(SHd)$ per query and $O(S^2Hd)$ over prefill, and therefore remains quadratic in context length.

\section{Why Does Linear Retrieval Work?}
\label{sec:analysis}


We now ask why removing the head-wise ReLUs preserves retrieval so well. Our analysis separates two sources of this behavior. First, a symmetric toy model shows that the ReLU score has an intrinsic preference for its signed linear component, providing a partial explanation even without learned structure. Beyond this intrinsic bias, trained Indexers exhibit additional learned structure: compressed keys form a concentrated cone that induces sign-stable heads, while learned head weights tend to take the opposite sign. The negative-head terms introduced by removing ReLU then tend to rank keys similarly to the positive-head contributions rather than act as random noise. Targeted interventions that disrupt only the learned head--weight pairing sharply reduce linear retrieval recall.
\subsection{A Symmetric Toy Model Favors the Linear Component}
\label{sec:null-motivation}

Using
$\operatorname{ReLU}(x)=(x+|x|)/2$, the exact indexer score can be decomposed as
\begingroup
\small
\setlength{\abovedisplayskip}{4pt}
\setlength{\belowdisplayskip}{4pt}
\begin{equation}
  I_{t,s}
  =
  \tfrac{1}{2}
  \bigg(
    \underbrace{\sum_h w_{t,h}q_{t,h}^{\top}k_s}_{L_{t,s}}
    +
    \underbrace{\sum_h w_{t,h}|q_{t,h}^{\top}k_s|}_{A_{t,s}}
  \bigg).
  \label{eq:relu-decomposition}
\end{equation}
\endgroup
where $L$ is the signed linear component and $A$ is the nonlinear
absolute-value component.

Under the symmetric assumptions of Proposition~\ref{prop:relu-null},
the exact score is more strongly correlated with $L$ than with $A$:
\begin{equation}
  \operatorname{Corr}(I,A)<1/\sqrt{2}< \operatorname{Corr}(I,L).
  \label{eq:null-correlation}
\end{equation}
For Gaussian activations, the correlation
$\operatorname{Corr}(I,L)$ becomes
$\sqrt{\pi/[2(\pi-1)]}\approx0.856$.  The complete statement and proof are
deferred to Proposition~\ref{prop:relu-null}. This toy model shows that part of the observed linear preference can arise from the ReLU decomposition itself, but does not explain the high Top-$K$
retrieval recall of the trained Indexer.


\subsection{Sign Structure Matters for Linear Retrieval}
\label{sec:analysis-puzzle}
We first examine whether this linear preference also holds in the trained Indexer, where the symmetric assumptions no longer hold. We use the same six-prompt 64K DeepSeek-V4-Flash-0731 pilot introduced in Fig.~\ref{fig:overview}; complete capture and sampling protocols are provided in Appendix~\ref{app:capture-protocol}.

\begin{figure}[t]
  \centering
  \includegraphics[width=\linewidth]{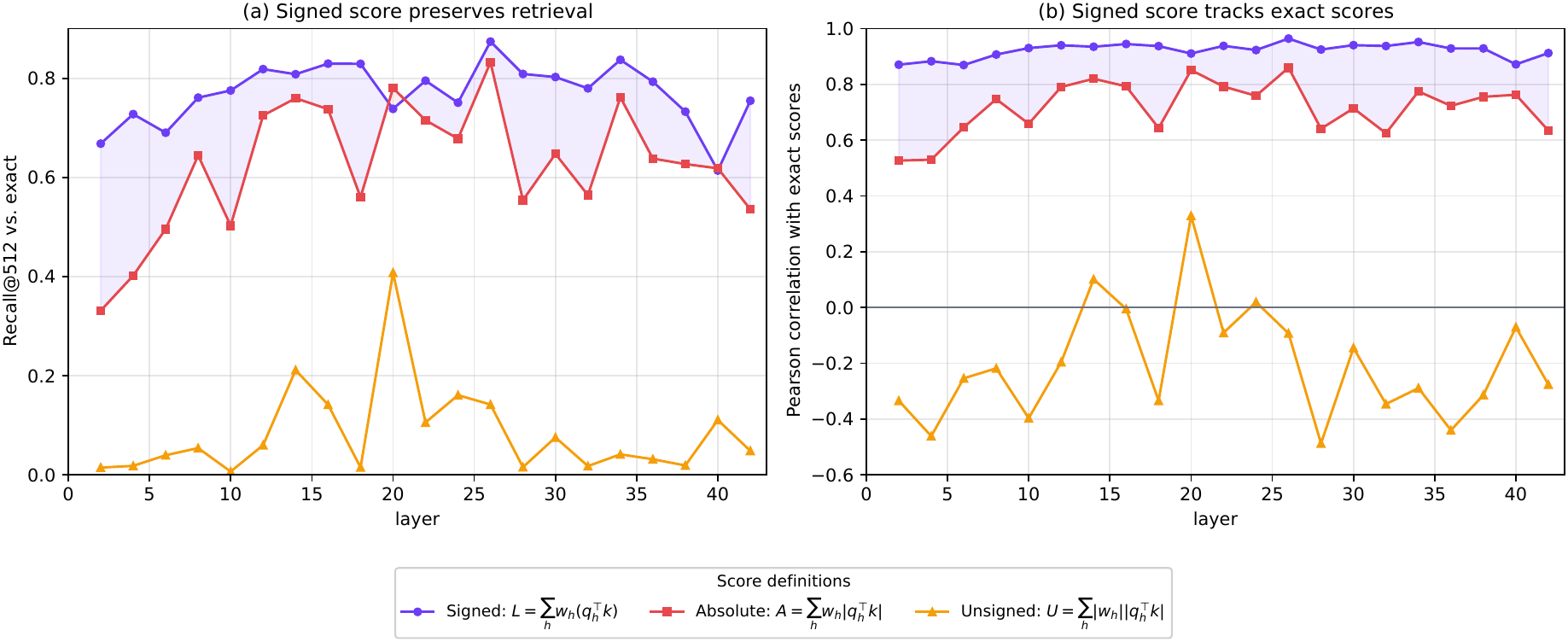}
  \caption{
Layer-wise comparison of the signed, absolute-value, and fully unsigned
scores in the trained V4 Indexer.
\textbf{(a)} The signed score achieves higher Top-$512$ recall than the
absolute-value score in 19 of 21 layers and than the fully unsigned score
in every layer.
\textbf{(b)} The signed score exhibits stronger Pearson correlation with
the exact scores than both alternatives in every layer.
Shading highlights the gap between the signed and absolute-value scores.
}
  \label{fig:layer-recall}
\end{figure}

Despite substantial violations of the assumptions of the toy model, the signed
linear score retains strong ranking signal across all 21 CSA layers. As shown in Fig.~\ref{fig:layer-recall}, its mean Pearson correlation with
the exact scores is $0.922$; it outperforms the absolute-value score in
correlation in every layer and in Top-$512$ recall in 19 of 21 layers.
By contrast, \textbf{the fully unsigned score has a mean correlation of $\bm{-0.205}$
and substantially lower recall}, showing that learned signs carry important retrieval structure.
We next characterize this sign structure and its interaction with the
learned head weights.




\subsection{A cone-shaped key manifold induces sign-stable heads}
\label{sec:sign-stable-heads}


Since ReLU acts directly on the query--key products $q_{t,h}^{\top}k_s$, we begin by examining their signs. In the trained Indexer, many heads exhibit an almost fixed activation sign over the empirical key distribution.

\begin{figure*}[t]
    \centering
    \includegraphics[width=\textwidth]{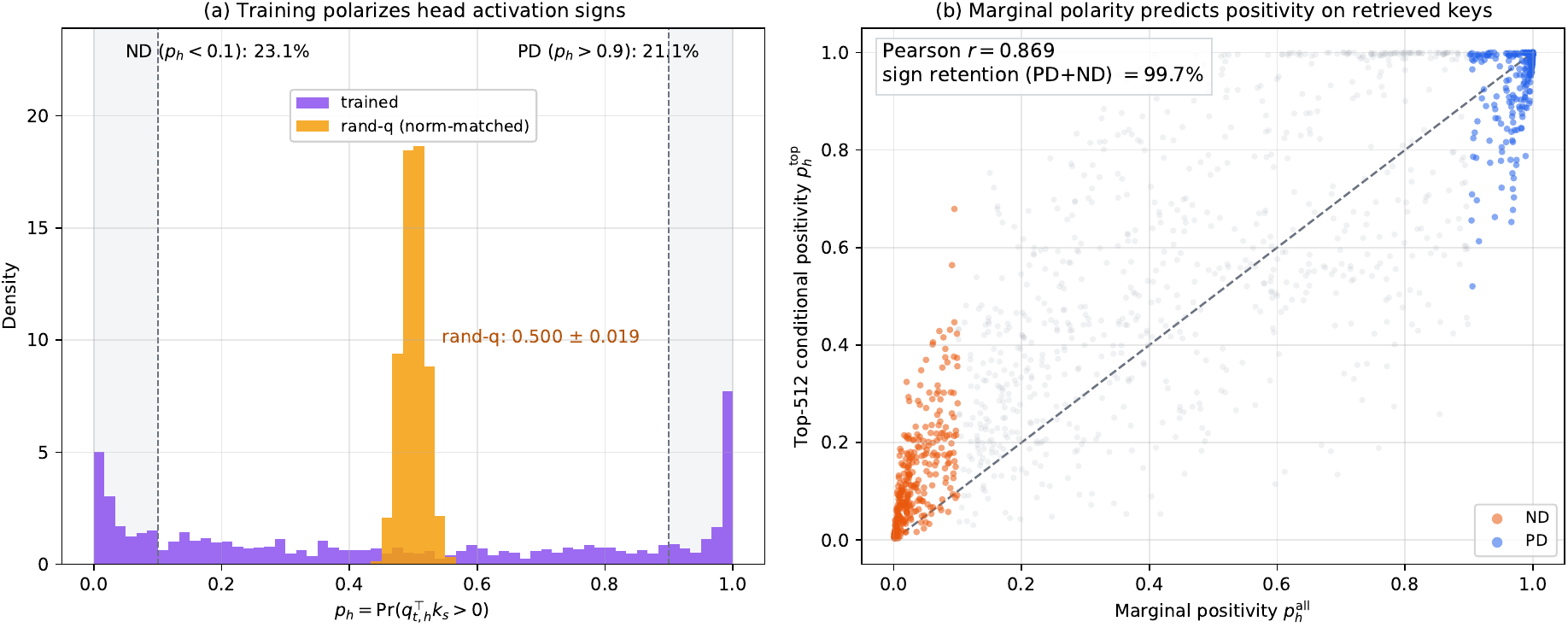}
    \caption{
The trained Indexer develops stable signs in its pre-ReLU query--key products.
\textbf{(a)} For many trained heads, the query--key products are almost always positive or almost always negative, unlike norm-matched random queries.
\textbf{(b)} The same dominant sign is largely preserved among the exact
Top-$512$ retrieved keys.
}
    \label{fig:polarization}
\end{figure*}

For each layer--head pair, we measure the fraction of observed query--key
products that are positive:
\begin{equation*}
    p_h^{\mathrm{all}}
    =
    \Pr\nolimits_{t,s}\left(q_{t,h}^{\top}k_s>0\right).
\end{equation*}
We classify a head as negative-dominant (ND) if
$p_h^{\mathrm{all}}<0.1$, positive-dominant (PD) if
$p_h^{\mathrm{all}}>0.9$, and mixed-sign (MID) otherwise. \textbf{Nearly half of trained heads have an almost fixed query--key product
sign.}
As shown in Fig.~\ref{fig:polarization}(a), in the trained indexer,
$23.1\%$ of heads are ND and $21.1\%$ are PD, producing a clear U-shaped distribution. By contrast, norm-matched random query directions
concentrate tightly around $0.5$. Head-wise sign stability is therefore
a learned property rather than a generic consequence of high-dimensional
dot products.

Fig~\ref{fig:polarization}(b) shows these dominant signs persist in the retrieval Top-$512$ entries. Define
\begin{equation*}
    p_h^{\mathrm{top}}
    =
    \Pr\nolimits_{t,s}\!\left(
        q_{t,h}^{\top}k_s>0
        \,\middle|\,
        s\in\operatorname{Top\text{-}512}(I_t)
    \right).
\end{equation*}
The sign pattern over all keys strongly predicts that within the exact
Top-$512$ set ($r=0.869$). Among the $594$ PD/ND layer--head pairs, $592$
retain the same dominant sign:
\begin{equation*}
\Pr\!\left[
    \left(p_h^{\mathrm{all}}-\tfrac12\right)
    \left(p_h^{\mathrm{top}}-\tfrac12\right)>0
    \,\middle|\,
    h\in\mathrm{PD}\cup\mathrm{ND}
\right]
={592}/{594}=99.7\%.
\label{eq:sign-retention}
\end{equation*}
All PD heads retain positive dominance, while $99.4\%$ of ND heads retain
negative dominance.



\begin{figure*}[t]
    \centering
    \includegraphics[width=\textwidth]{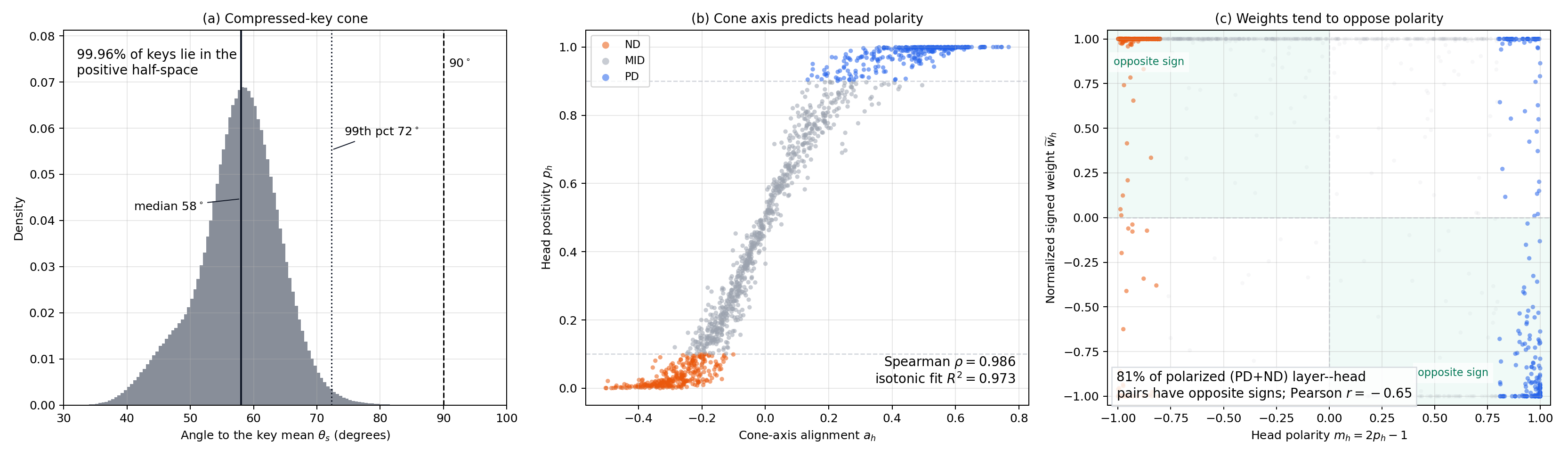}
    \caption{
Key geometry and learned head--weight pairing support linear retrieval.
\textbf{(a)} Compressed keys concentrate around a common mean direction.
\textbf{(b)} Alignment with this direction predicts the dominant head sign.
\textbf{(c)} Learned weight signs tend to oppose this sign.
}
    \label{fig:cone}
\end{figure*}

To understand where this stable sign behavior comes from, we examine the
geometry of the compressed keys. For each layer--prompt cache, let
$\mu_k=\mathbb{E}_s[k_s]$ denote its mean compressed-key vector.
As shown in Fig.~\ref{fig:cone}(a), across 2.06 million compressed keys,
$99.96\%$ satisfy $k_s^\top\mu_k>0$. The median and 99th-percentile
angles to $\mu_k$ are $58^\circ$ and $72^\circ$, respectively.
Thus, across layers and prompts, \textbf{compressed keys consistently form a cone
lying almost entirely within the positive half-space} defined by their
specific mean axis. This geometry makes a head's sign behavior predictable from its position
relative to the cone axis. For each layer--head pair, define its mean
cone-axis alignment as
\begin{equation*}
    a_h =
    \mathbb{E}_{t}
    \left[
        \cos\!\left(q_{t,h},\mu_k\right)
    \right].
\end{equation*}
Alignment $a_h$ almost completely orders the observed positivity
$p_h^{\mathrm{all}}$: their Spearman correlation is $\rho=0.986$
(Fig.~\ref{fig:cone}(b)). \textbf{Heads pointing into the cone become PD, heads
pointing away from it become ND}, and only heads near the cone equator
remain MID. The observed sign stability is therefore a direct consequence
of the learned query directions interacting with the key cone
manifold.

\subsection{Learned weights align PD and ND heads into a common direction}
\label{sec:weight-pairing}


Sign stability alone does not explain why the linear score preserves retrieval. PD and ND heads tend to point in opposite directions relative to the key mean, so their contributions could cancel when the weighted queries are summed. We find that the learned head weights systematically take the opposite sign to the dominant head sign, bringing these weighted query directions into alignment.

To quantify this relation, define
\begin{equation*}
    m_h = 2p_h^{\mathrm{all}}-1,
    \qquad
    \widetilde w_h =
    \frac{\mathbb{E}_t[w_{t,h}]}
         {\mathbb{E}_t[|w_{t,h}|]}.
\end{equation*}
Here, $m_h\in[-1,1]$ summarizes the dominant query--key product sign, $m_h\approx+1$ means that the products $q_{t,h}^\top k_s$ are almost always
positive, indicating a PD head, whereas $m_h\approx-1$ means they are almost always negative.
Likewise, $\widetilde w_h\in[-1,1]$ summarizes the dominant sign of the learned head weight, $\widetilde w_h\approx +1$ or $-1$ means that the weight is predominantly positive or negative, respectively.

Across PD/ND heads, $m_h$ and $\widetilde w_h$ have
Pearson correlation $r=-0.65$, and \textbf{$\bm{81\%}$ of heads have opposite signs}
(Fig.~\ref{fig:cone}(c)). The same tendency holds at individual query rows:
$w_{t,h}$ and $q_{t,h}^{\top}\mu_k$ have opposite signs for $80.0\%$ of
PD/ND query--head instances, compared with $70.9\%$ across all heads.


Empirically, the query projection onto the mean-key direction and the
learned head weight typically have opposite signs:
\begin{equation*}
\begin{aligned}
    q_h^\top \mu_k > 0,\quad w_h < 0
        &\qquad &&\text{for PD heads},\\
    q_h^\top \mu_k < 0,\quad w_h > 0
        &&&\text{for ND heads},
\end{aligned}
\qquad\Longrightarrow\qquad
    (w_h q_h)^\top \mu_k < 0
    \quad\text{in both cases}.
\label{eq:polarity-fold}
\end{equation*}


Thus, PD and ND heads point in opposite directions before weighting, but their weighted query vectors tend to align. This learned head--weight pairing makes the exactly folded query $\bar q_t=\sum_h w_{t,h}q_{t,h}$ a coherent retrieval direction. Its importance is confirmed by direct interventions: \textbf{permuting the head weights or randomizing their signs while keeping the trained $q$ and $k$ fixed sharply reduces linear retrieval recall across nearly all layers} (see Appendix~\ref{app:rand-w}).

\subsection{Errors introduced by removing ReLU are structured}
\label{sec:structured-error}


The preceding analysis explains why the weighted PD and ND head directions become aligned, but a remaining question is whether the score errors introduced by removing ReLU disrupt retrieval. For PD heads, ReLU keeps most query–key products, whereas for ND heads it suppresses most of them. Thus, removing ReLU primarily restores ND-head contributions that are absent from the exact score. The key question is whether these additional terms preserve or arbitrarily perturb the key ranking.

For each query and $G\in\{\mathrm{PD},\mathrm{ND}\}$, define the contributions of group $G$ as follows:
\begin{equation*}
v_t^G \coloneqq \sum_{h\in G} w_{t,h}q_{t,h},
\qquad
C_{t,s}^G \coloneqq (v_t^G)^\top k_s
= \sum_{h\in G} w_{t,h}q_{t,h}^{\top}k_s.
\label{eq:group-contributions}
\vspace{-10pt}
\end{equation*}

Under this notation, $C_{t,s}^{\mathrm{PD}}$ approximates the PD-head contribution to both the exact and linear scores, whereas $C_{t,s}^{\mathrm{ND}}$ is largely suppressed in the exact score but restored in the linear score. If the restored ND term were arbitrary noise, it would exhibit little agreement with $C_{t,s}^{\mathrm{PD}}$ across keys and would consequently perturb the key ranking.

\begin{figure*}[t]
    \centering
    \includegraphics[width=\textwidth]
    {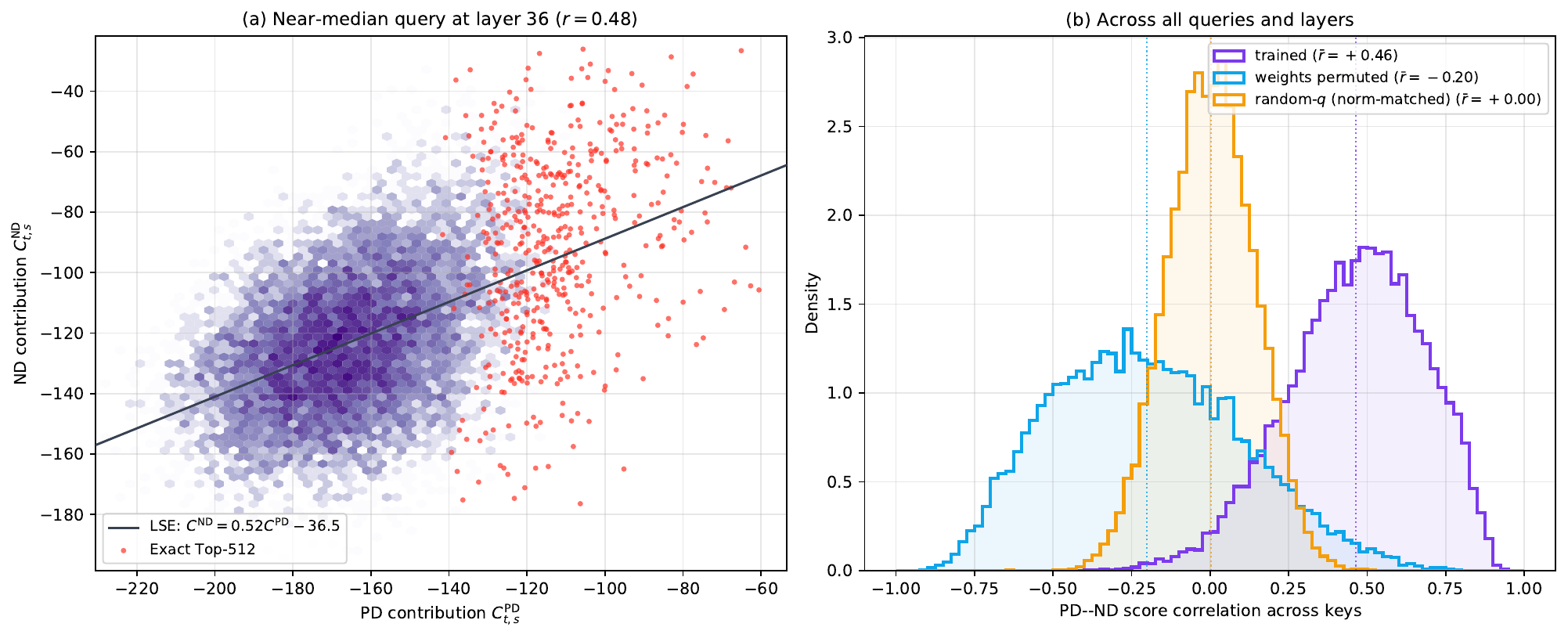}
    \caption{
Learned head--weight pairing aligns PD and ND contributions.
\textbf{(a)} Their contributions are positively correlated; exact Top-$512$ keys are in red.
\textbf{(b)} Pairing yields positive PD--ND correlation, whereas
weight permutation reverses it and
    norm-matched random queries yield no correlation.
}
    \label{fig:group-contributions}
    \vspace{-10pt}
\end{figure*}

Instead, \textbf{the ND and PD contributions are positively correlated and tend to favor the same high-scoring keys.} Figure~\ref{fig:group-contributions}(a) shows a representative query--layer
instance, where the PD and ND contributions have Pearson correlation $r=0.48$
across all valid keys, with the exact Top-$512$ in red. Across all $16{,}128$ query--layer instances, the mean per-query Pearson score correlation is $\bar r=0.46$ (Fig.~\ref{fig:group-contributions}(b)), while the mean Spearman rank correlation is $\bar\rho=0.44$ (Fig.~\ref{fig:pd-nd-rank-tail}(a)). Their Top-$512$ sets overlap by $28\%$, compared with about $4.1\%$ expected from random Top-$512$ sets (Fig.~\ref{fig:pd-nd-rank-tail}(b)).

Permuting weights across heads makes both mean correlations negative
($\bar r=-0.20$, $\bar\rho=-0.19$) and reduces the Top-$512$ overlap to
chance level; norm-matched random queries likewise yield near-zero
correlations and chance-level overlap. Complete metric definitions and the
rank-correlation and Top-$512$-overlap distributions are provided in
Appendix~\ref{app:pd-nd-alignment}. 

Together, these results show that \rev{the restored ND contributions are structured rather than random: learned head--weight pairing makes them favor similar keys to the PD contributions, helping preserve retrieval. 
We further extend the analysis to MID heads in Appendix~\ref{app:mid-heads}, examining their retrieval effects and weight--sign pairing through selective interventions and alignment measurements.}

\paragraph{Generality of the learned structure.}
The learned structure is not specific to the six-prompt 64K V4 pilot.
It holds across domains and context lengths.
It also remains stable through training, appearing in the Base checkpoint
and persisting after post-training. The same structure recurs throughout DSA Indexers of DeepSeek-V3.2~\citep{deepseek2025v32} and CSA2 Indexers of
DeepSeek-V4.1-Flash~\citep{deepseekai2026deepseekv41flash}, covering both full-scan and hierarchical reindex layers.
\rev{Beyond DeepSeek, we also observe high-recall linear retrieval in
Qwen3.8-Flash-Next's QSA indexer~\citep{qwen2026qsa}, which uses four heads without
query-dependent head weights.}
Detailed results are provided
in Appendix~\ref{app:generalization}.

\section{Method: The Linear Indexer}
\label{sec:method}

\paragraph{Folded linear score.}
The analysis above establishes the signed linear score $L_{t,s}$ as a
strong retrieval proxy for the original Lightning Indexer. Unlike the
original score $I_{t,s}$, $L_{t,s}$ is linear in the key:
\begingroup
\small
\setlength{\abovedisplayskip}{4pt}
\setlength{\belowdisplayskip}{4pt}
\begin{equation}
L_{t,s}
=
\sum_{h=1}^{H} w_{t,h}q_{t,h}^{\top}k_s
=
(\sum_{h=1}^{H}w_{t,h}q_{t,h})^{\top}k_s
=
\bar q_t^{\top}k_s,
\qquad
\bar q_t=\sum_{h=1}^{H}w_{t,h}q_{t,h}.
\end{equation}
\endgroup
The $H$ weighted query heads are folded before
the global key scan, replacing $H$ head-wise dot products per key with one.
The transformation can apply to DSA, CSA and CSA2 without training.

\paragraph{Direct and refined retrieval.}
For each query $t$ and a candidate budget $B\geq K$, define
$
    \mathcal{C}_B(t)=\operatorname{TopB}_s(L_{t,s}).
$
The Linear Indexer returns
\begingroup
\small
\setlength{\abovedisplayskip}{4pt}
\setlength{\belowdisplayskip}{4pt}
\begin{equation}
\mathcal{T}^{\mathrm{LI}}_K(t)=
\begin{cases}
    \mathcal{C}_K(t), & B=K,\\[2pt]
    \operatorname{TopK}_{s\in\mathcal{C}_B(t)}(I_{t,s}), & B>K.
\end{cases}
\end{equation}
\endgroup
$B=K$ gives \emph{direct mode}, whereas $B>K$ invokes \emph{refined mode}
by reranking $\mathcal{C}_B(t)$ with the original scorer. The proposal
budget $B$ is the parameter that controls the
retrieval--compute tradeoff. The complete procedure is summarized in
Algorithm~\ref{alg:linear-indexer} in Appendix~\ref{app:algorithm}.

\paragraph{Computational cost.}
For a single query over $S$ indexed keys, the original Lightning Indexer
requires $O(SHd)$ arithmetic, excluding selection overhead. The Linear
Indexer folds the weighted query heads in $O(Hd)$ and scans all keys once
in $O(Sd)$. In refined mode, nonlinear rescoring over the proposal set adds
$O(BHd)$, reducing
$
    O(SHd)$ to $
    O(Hd+Sd+BHd).
$
The corresponding ideal arithmetic reduction is
$
    \frac{SH}{H+S+BH}
    =
    \frac{H}{1+H/S+BH/S},
$
which approaches $H$ as $S$ grows for fixed $B$. In direct mode,
refinement vanishes and the cost reduces to $O(Hd+Sd)$.

\section{Experiments}
\label{sec:experiments}

\subsection{Setup}
\label{sec:setup}
Our primary model is DeepSeek-V4-Flash-0731, which contains 21 CSA layers, 64 indexer heads with dimension $d=128$, a compression ratio of $4$, and a final retrieval budget $K=512$. Cross-model experiments use DeepSeek-V3.2, whose 61 DSA indexer layers operate on uncompressed tokens with $K=2048$. On V4, candidate-level analyses use $B\in\{512,1024,2048,4096\}$, while
served TTFT and downstream evaluations use
$B\in\{512,1024,2048\}$. Candidate-level analyses are performed on matched V4 and V3.2 capture suites; experiment-specific context lengths, query sampling, and capture protocols are described in Appendix~\ref{app:capture-protocol}. 

Indexer latency is measured on a single NVIDIA H20 96GB GPU,
while served TTFT is measured for a single request on
$8\times$ H20 96GB GPUs with tensor parallelism 8 and FP8 KV
cache. \rev{Prefill chunks contain 8,192 tokens for V4 and 2,048
tokens for V3.2 due to the memory limit. On V3.2, end-to-end evaluations compare Exact DSA, HISA~\citep{hisa2026}, MISA~\citep{misa2026},
and direct Linear Indexer at the native $K=2048$ budget. HISA uses 128-token blocks with a proposal budget
$B=8192$, while MISA uses 1,024-token blocks
for routing and selects $h=8$ of the 64 indexer heads per query.
These V3.2 replacements operate only during prefill; decoding retains
Exact DSA.}
Further implementation and measurement details are given in
Appendix~\ref{app:implementation}.

\rev{On V4}, downstream quality is evaluated on LongBench-v2~\citep{bai-etal-2025-longbench}
and RULER~\citep{hsieh2024ruler} at context lengths up to 256K using the
\texttt{lm-evaluation-harness}~\citep{eval-harness}. We retain 407 of the
503 LongBench-v2 examples after excluding inputs beyond the 256K
evaluation limit.
\rev{For V3.2, whose configured maximum context length is 160K,
we evaluate all compared methods on the same 316 LongBench-v2
examples with inputs up to 128K and on RULER at 128K.}

\subsection{Retrieval–efficiency tradeoff}
\label{sec:budget-tradeoff}

 Candidate recall measures the fraction of the exact Top-$K$ set covered by the linear Top-$B$ proposal. We additionally measure retained attention mass, i.e., the fraction of the original CSA attention mass on the exact Top-$K$ compressed entries that is preserved by our final selection. Both metrics are paired with measured single-layer indexer latency on the 12-domain 64K V4 Diverse capture.

\begin{figure*}[t]
    \centering
    \includegraphics[width=0.485\textwidth]
    {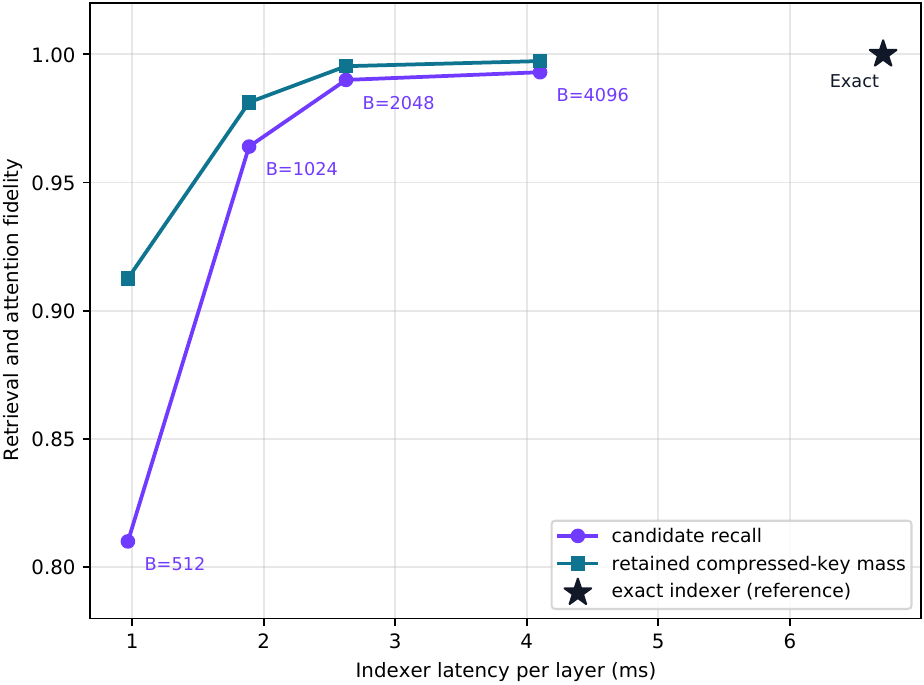}
    \hfill
    \includegraphics[width=0.485\textwidth]
    {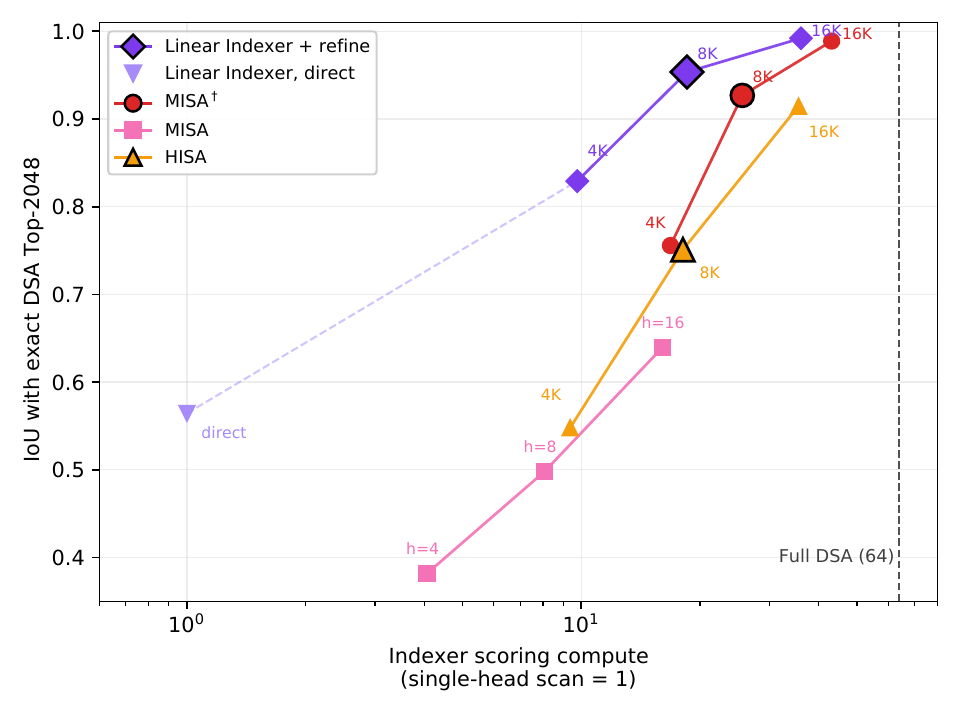}
    \caption{
\textbf{(a)} Retrieval--efficiency tradeoff on DeepSeek-V4-Flash at 64K Diverse capture.
Candidate recall and retained attention mass, normalized without the attention sink, are shown
against indexer latency for different $B$; the star denotes the exact 
indexer.
\textbf{(b)} Pareto frontier of proposal quality versus normalized indexer compute
on DeepSeek-V3.2. Compute counts query--key scoring arithmetic only and is normalized so that one full single-head scan has cost $1$.
Labels denote the first-stage proposal budget $B$; black outlines mark
$B=8192$, and the dashed line denotes full 64-head DSA.
}
    \label{fig:retrieval-efficiency}
    \vspace{-10pt}
\end{figure*}


\textbf{The Linear Indexer preserves high-attention entries at 
lower latency.}
Figure~\ref{fig:retrieval-efficiency}(a) shows that direct $B=512$
retrieval covers $81.0\%$ of the exact Top-$512$ set while retaining
$91.3\%$ of compressed-key attention mass. At $B=2048$, these values
reach $99.0\%$ and $99.5\%$, respectively, while increasing to $B=4096$
brings only marginal fidelity gains at substantially higher latency. Thus, increasing $B$ mainly recovers the low-attention tail, at the cost of
higher latency. Even direct $B=512$ retrieval already preserves most of the
attention mass, indicating that the highest-attention entries are largely
retained. Additional retrieval and attention-fidelity results are
provided in Appendix~\ref{app:retrieval-fidelity}.

\subsection{Comparison with alternative proposal mechanisms}
\label{sec:proposal-baselines}


We compare the Linear Indexer with MISA~\citep{misa2026} and HISA~\citep{hisa2026} on DeepSeek-V3.2. HISA filters the key axis at the
block level, whereas MISA first pools keys into blocks and then routes each query to $h$ of the $64$ indexer heads. MISA$^\dagger$ uses the $8$-head router to propose
Top-$B$ candidates and reranks them with the original $64$-head DSA scorer.
All methods use the same query rows with more than $16{,}384$ visible tokens
and the same final budget $K=2048$. Following MISA and HISA, we measure proposal quality by IoU with the exact Top-$K$ set. Full details and results are provided in Appendix~\ref{app:proposal-baselines}.


\textbf{The Linear Indexer pushes the retrieval--compute Pareto frontier.}
Figure~\ref{fig:retrieval-efficiency}(b) compares the tested proposal
mechanisms under matched scoring compute. Compute is normalized so that one
full single-head scan costs $1$. This hardware-independent metric counts
scoring operations while excluding preprocessing and selection; wall-clock
latency on 64K capture is reported in
Table~\ref{tab:v32-baseline-latency} in Appendix~\ref{app:proposal-baselines}. The direct Linear
Indexer achieves $0.564$ IoU at cost $1.00$, compared with $0.498$ at $8.06$
for MISA. At the common $B=8192$ two-stage budget, the Linear Indexer reaches
$0.954$ IoU at cost $18.53$, versus $0.927$ at $25.59$ for MISA$^\dagger$;
HISA reaches $0.751$ at a similar cost of $18.10$.
Thus, folding the weighted query heads into a single scan provides higher proposal quality than head routing or block-level key filtering under comparable compute. 

\subsection{Indexer and prefill efficiency}
\label{sec:system-efficiency}

\begin{figure}[t]
    \centering
    \includegraphics[width=\linewidth]{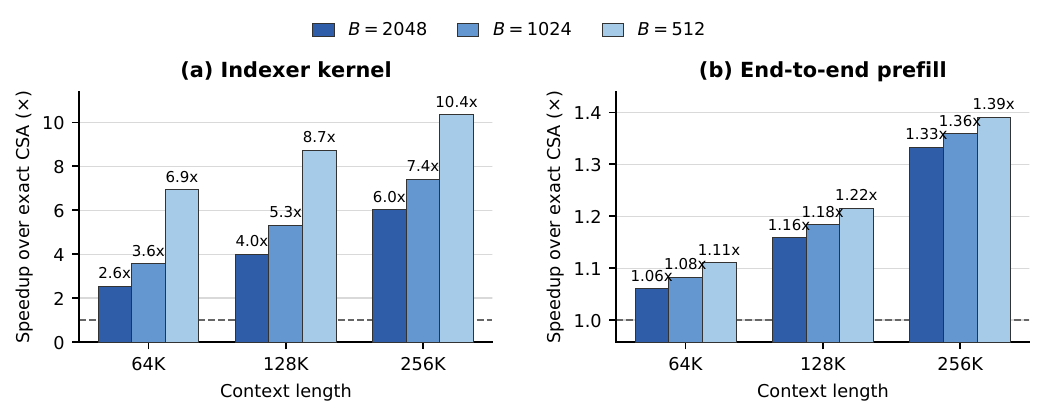}
    \caption{
        Speedup over exact CSA for
        \textbf{(a)} a single-layer indexer on one H20 and
        \textbf{(b)} single-request prefill TTFT on $8\times$H20 with TP8.
        Dashed lines mark $1\times$.
    }
    \label{fig:system-speedup}
\end{figure}

Figure~\ref{fig:system-speedup} reports single-layer indexer and
end-to-end prefill speedups on DeepSeek-V4-Flash at 64K--256K. \rev{Table~\ref{tab:v32-ttft} extends the served TTFT comparison to
DeepSeek-V3.2 at 32K--128K, including HISA and MISA baselines. }Full results and settings
are provided in Appendix~\ref{app:system-results}.

\textbf{Indexer acceleration translates into growing end-to-end prefill
speedups at long context.} Both Indexer and prefill speedups increase consistently with sequence length across budgets. Even at 8K context, the direct mode Linear Indexer with $B=512$ is already $2.3\times$ faster than the exact CSA Indexer (Fig.~\ref{fig:indexer-scaling}). 
At 256K, the Linear Indexer achieves $6.0\times$--$10.4\times$ indexer
speedup, translating into a $1.33\times$--$1.39\times$ TTFT speedup. A batch-size-1 profile further shows that the CSA indexer share of prefill GPU busy time grows from $7.2\%$ at 16K to
$33.3\%$ at 256K (Fig.~\ref{fig:prefill-breakdown}). This explains why
the end-to-end gains grow with context length while remaining smaller
than the indexer-level gains.

\rev{\textbf{Direct Linear Indexer delivers the lowest TTFT across baselines on token-level DSA.}
On DeepSeek-V3.2, its speedup over Exact DSA increases from
$1.19\times$ at 32K to $1.38\times$ at 64K and $1.73\times$
at 128K (Table~\ref{tab:v32-ttft}). At 128K, TTFT decreases
from 69.49\,s to 40.08\,s, compared with 45.70\,s for HISA
and 52.18\,s for MISA under the same serving configuration. The larger end-to-end speedup on V3.2 than V4 is consistent with its
greater indexing workload: DSA scores uncompressed token-level
keys and invokes an Indexer at every layer.}

\begin{table}[t]
  \centering
  \small
  \setlength{\tabcolsep}{6pt}
  \caption{
  \rev{Served TTFT on DeepSeek-V3.2 under the same serving
  configuration. All methods retain the native final budget
  $K=2048$ and modify indexing only during prefill.
  Each entry reports latency in seconds, with speedup over
Exact DSA shown in parentheses for the other methods.}
  }
  \label{tab:v32-ttft}
  \begin{tabular}{lccc}
    \toprule
    Method & 32K & 64K & 128K \\
    \midrule
    Exact DSA
      & 10.45 
      & 25.27 
      & 69.49  \\
    HISA, $B=8192$
      & 11.03 ($0.95\times$)
      & 22.48 ($1.12\times$)
      & 45.70 ($1.52\times$) \\
    MISA, $h=8$
      & 9.79 ($1.07\times$)
      & 21.76 ($1.16\times$)
      & 52.18 ($1.33\times$) \\
    Linear direct, $B=2048$
      & \textbf{8.80} ($\mathbf{1.19\times}$)
      & \textbf{18.34} ($\mathbf{1.38\times}$)
      & \textbf{40.08} ($\mathbf{1.73\times}$) \\
    \bottomrule
  \end{tabular}
\end{table}

\subsection{Downstream quality on long-context benchmarks}
\label{sec:downstream}

\rev{On V4,} we evaluate the exact CSA indexer and three Linear Indexer budgets, $B \in \{512,1024,2048\}$, on LongBench-v2~\citep{bai-etal-2025-longbench} and RULER~\citep{hsieh2024ruler} at context
lengths up to 256K. \rev{On V3.2, we additionally compare Exact DSA, HISA, MISA, and
direct Linear Indexer on LongBench-v2 with inputs up to 128K and RULER at 128K.} Full
evaluation protocols, confidence intervals, and task-level results are
provided in Appendix~\ref{app:downstream-details}. 

We do not additionally evaluate short-input
benchmarks, since for any input with at most 512 indexed entries \rev{in V4 or 2,048 tokens in V3.2}, even
the smallest candidate budget selects all available \rev{candidates} and
therefore produces exactly the same selected set as exact \rev{Indexer}.

\begin{table}[t]
    \centering
    \small
    \setlength{\tabcolsep}{5.5pt}
    \caption{
        Downstream quality under different candidate budgets.
    RULER reports the mean score over 13 tasks at each context length,
    with \emph{Mean} averaging across the four context lengths;
    LongBench-v2 reports accuracy. Higher is better.
    }
    \label{tab:downstream-quality}
    \begin{tabular}{@{}lccccccc@{}}
        \toprule
        & & \multicolumn{5}{c}{RULER}
        & \multicolumn{1}{c}{LongBench-v2} \\
        \cmidrule(lr){3-7}
        \cmidrule(l){8-8}
        Method & $B$
        & 32K & 64K & 128K & 256K & Mean
        & Acc. \\
        \midrule
        Exact CSA
        & --   & 0.954 & 0.938 & 0.948 & 0.942 & 0.945 & 0.484 \\
        \midrule
        Linear Indexer
        & 2048 & 0.952 & 0.934 & 0.948 & 0.944 & 0.944 & 0.499 \\
        & 1024 & 0.959 & 0.943 & 0.951 & 0.944 & 0.949 & 0.484 \\
        & 512  & 0.956 & 0.939 & 0.944 & 0.943 & 0.945 & 0.484 \\
        \bottomrule
    \end{tabular}
\end{table}

\textbf{The Linear Indexer preserves downstream quality across candidate
budgets.}
\rev{In Tab.~\ref{tab:downstream-quality}, }LongBench-v2 accuracy remains between 0.484 and 0.499 across the three
budgets, compared with .484 for exact CSA, while mean RULER scores remain
between .944 and .949 versus .945. Notably, direct retrieval at $B=512$
matches exact CSA on both LongBench-v2 and mean RULER, and
remains comparable at 256K. Consequently, reducing the candidate budget from $B=2048$ to the direct
$B=512$ setting produces no systematic downstream degradation through
256K context.

\rev{\textbf{Linear Indexer retains comparable downstream
quality on token-level DSA and outperforms the baselines.}
On V3.2, direct Linear Indexer achieves 0.484 accuracy on
LongBench-v2 and a mean RULER score of 0.882 at 128K,
compared with 0.481 and 0.889 for Exact DSA
as shown in Table~\ref{tab:v32-quality}. HISA and MISA obtain
LongBench-v2 accuracies of 0.421 and 0.424, and RULER scores
of 0.592 and 0.814, respectively.
Together with the $1.73\times$ TTFT speedup at 128K,
these results demonstrate a favorable quality--latency
tradeoff without refinement or retraining.}

\begin{table}[t]
  \centering
  \small
  \setlength{\tabcolsep}{9pt}
  \caption{
  \rev{Downstream quality on DeepSeek-V3.2.
  RULER reports the mean score over 13 tasks at 128K;
  LongBench-v2 reports accuracy. Higher is better.}
  }
  \label{tab:v32-quality}
  \begin{tabular}{llcc}
    \toprule
    & & RULER & LongBench-v2 \\
    \cmidrule(lr){3-3}
    \cmidrule(lr){4-4}
    Method & Setting & 128K & Acc. \\
    \midrule
    Exact DSA & -- & 0.889 & 0.481 \\
    \midrule
    HISA & $B=8192$ & 0.592 & 0.421 \\
    MISA & $h=8$ & 0.814 & 0.424 \\
    Linear Indexer & $B=2048$
      & 0.882 & 0.484 \\
    \bottomrule
  \end{tabular}
\end{table}

\vspace{-0.8\baselineskip}
\section{Limitations}

Our mechanistic explanation is post hoc: we characterize learned structure that makes the linear score an effective retrieval proxy, but not how it emerges
during training. \rev{Broader architectural and longer-context generalization remains to be explored.} The Linear Indexer also does not accelerate decoding in our serving regime: it reduces indexer arithmetic but leaves the memory traffic unchanged. Finally, our Triton implementation is not fully optimized and does not represent the performance ceiling of the Linear Indexer.

\vspace{-0.8\baselineskip}
\section{Conclusion}

We identify strong linear retrieval redundancy across three DeepSeek
Indexer designs and trace it to learned
head--weight structure. Exploiting this property, the training-free \emph{Linear Indexer} removes the head-wise ReLUs and folds the weighted query heads exactly before the global scan. Our results show that this substantially reduces long-context indexing cost while preserving attention fidelity and downstream quality. These findings also motivate training sparse-attention indexers natively with the folded linear score, potentially reducing their long-context training cost.

\section*{Reproducibility Statement}

Our public repository includes data preparation and capture scripts,
mechanistic analysis code, GPU kernels, and evaluation pipelines.
We also provide aggregated results and scripts to reproduce the
figures and tables in this paper. Detailed experimental protocols
and implementation settings are provided in the appendix.

\section*{AI Use Statement}

Generative AI tools were used at several stages of this work. The core idea
of the Linear Indexer, the overall research direction, and the principal
research hypotheses were conceived by the authors. AI tools subsequently
assisted with preliminary empirical validation, feedback on research
methodology and experimental design, and exploratory analysis and
interpretation of experimental results. All reported statistics, figures,
and conclusions were independently verified by the authors against the
underlying data.

AI tools also assisted with the mathematical analysis. The authors formulated
the mathematical claim and conceptual setup underlying the stylized toy model,
after which AI tools assisted in deriving and drafting an initial proof. The
authors subsequently checked, revised and polished the proof, its assumptions, and all
resulting mathematical claims.

For implementation, AI tools generated portions of the implementation and
analysis code, including parts of the Linear Indexer kernels, and assisted
with debugging and performance optimization. The Linear Indexer algorithm
and its conceptual design were specified by the authors. All AI-generated
code was reviewed, executed, tested, and validated by the authors against
the intended computation.

AI tools also assisted with code used to sample and assemble capture datasets
from existing real datasets under author-specified protocols, as well as with
figure design and preparation. No synthetic data generated by AI tools were
used. AI tools were not used for translation.

Finally, AI tools assisted with literature search and related-work discovery,
manuscript organization, drafting and revising portions of the paper and language
editing. All cited sources and AI-assisted research
suggestions, mathematical arguments, code, data-processing procedures,
experimental analyses, figures, and manuscript text were reviewed by the
authors. All reported numerical results were obtained by executing the
authors' experimental pipelines. The authors take full responsibility for
the final content, claims, code, and results of this work.

\bibliographystyle{iclr2027_conference}
\bibliography{references}

@inproceedings{vaswani2017attention,
  author       = {Ashish Vaswani and
                  Noam Shazeer and
                  Niki Parmar and
                  Jakob Uszkoreit and
                  Llion Jones and
                  Aidan N. Gomez and
                  Lukasz Kaiser and
                  Illia Polosukhin},
  editor       = {Isabelle Guyon and
                  Ulrike von Luxburg and
                  Samy Bengio and
                  Hanna M. Wallach and
                  Rob Fergus and
                  S. V. N. Vishwanathan and
                  Roman Garnett},
  title        = {Attention is All you Need},
  booktitle    = {Advances in Neural Information Processing Systems 30: Annual Conference
                  on Neural Information Processing Systems 2017, December 4-9, 2017,
                  Long Beach, CA, {USA}},
  pages        = {5998--6008},
  year         = {2017},
  url          = {https://proceedings.neurips.cc/paper/2017/hash/3f5ee243547dee91fbd053c1c4a845aa-Abstract.html},
  bibsource    = {dblp computer science bibliography, https://dblp.org}
}

@inproceedings{katharopoulos2020transformers,
  author       = {Angelos Katharopoulos and
                  Apoorv Vyas and
                  Nikolaos Pappas and
                  Fran{\c{c}}ois Fleuret},
  title        = {Transformers are RNNs: Fast Autoregressive Transformers with Linear
                  Attention},
  booktitle    = {Proceedings of the 37th International Conference on Machine Learning,
                  {ICML} 2020, 13-18 July 2020, Virtual Event},
  series       = {Proceedings of Machine Learning Research},
  volume       = {119},
  pages        = {5156--5165},
  publisher    = {{PMLR}},
  year         = {2020},
  url          = {http://proceedings.mlr.press/v119/katharopoulos20a.html},
  bibsource    = {dblp computer science bibliography, https://dblp.org}
}

@inproceedings{choromanski2021performers,
  author       = {Krzysztof Marcin Choromanski and
                  Valerii Likhosherstov and
                  David Dohan and
                  Xingyou Song and
                  Andreea Gane and
                  Tam{\'{a}}s Sarl{\'{o}}s and
                  Peter Hawkins and
                  Jared Quincy Davis and
                  Afroz Mohiuddin and
                  Lukasz Kaiser and
                  David Benjamin Belanger and
                  Lucy J. Colwell and
                  Adrian Weller},
  title        = {Rethinking Attention with Performers},
  booktitle    = {9th International Conference on Learning Representations, {ICLR} 2021,
                  Virtual Event, Austria, May 3-7, 2021},
  publisher    = {OpenReview.net},
  year         = {2021},
  url          = {https://openreview.net/forum?id=Ua6zuk0WRH},
  bibsource    = {dblp computer science bibliography, https://dblp.org}
}

@inproceedings{yang2025gated,
  author       = {Songlin Yang and
                  Jan Kautz and
                  Ali Hatamizadeh},
  title        = {Gated Delta Networks: Improving Mamba2 with Delta Rule},
  booktitle    = {The Thirteenth International Conference on Learning Representations,
                  {ICLR} 2025, Singapore, April 24-28, 2025},
  publisher    = {OpenReview.net},
  year         = {2025},
  url          = {https://openreview.net/forum?id=r8H7xhYPwz},
  bibsource    = {dblp computer science bibliography, https://dblp.org}
}

@article{kimi2025linear,
  author       = {Yu Zhang and
                  Zongyu Lin and
                  Xingcheng Yao and
                  Jiaxi Hu and
                  Fanqing Meng and
                  Chengyin Liu and
                  Xin Men and
                  Songlin Yang and
                  Zhiyuan Li and
                  Wentao Li and
                  Enzhe Lu and
                  Weizhou Liu and
                  Yanru Chen and
                  Weixin Xu and
                  Longhui Yu and
                  Yejie Wang and
                  Yu Fan and
                  Longguang Zhong and
                  Enming Yuan and
                  Dehao Zhang and
                  Yizhi Zhang and
                  T. Y. Liu and
                  Haiming Wang and
                  Shengjun Fang and
                  Weiran He and
                  Shaowei Liu and
                  Yiwei Li and
                  Jianlin Su and
                  Jiezhong Qiu and
                  Bo Pang and
                  Junjie Yan and
                  Zhejun Jiang and
                  Weixiao Huang and
                  Bohong Yin and
                  Jiacheng You and
                  Chu Wei and
                  Zhengtao Wang and
                  Chao Hong and
                  Yutian Chen and
                  Guanduo Chen and
                  Yucheng Wang and
                  Huabin Zheng and
                  Feng Wang and
                  Yibo Liu and
                  Mengnan Dong and
                  Zheng Zhang and
                  Siyuan Pan and
                  Wenhao Wu and
                  Yuhao Wu and
                  Longyu Guan and
                  Jiawen Tao and
                  Guohong Fu and
                  Xinran Xu and
                  Yuzhi Wang and
                  Guokun Lai and
                  Yuxin Wu and
                  Xinyu Zhou and
                  Zhilin Yang and
                  Yulun Du},
  title        = {Kimi Linear: An Expressive, Efficient Attention Architecture},
  journal      = {CoRR},
  volume       = {abs/2510.26692},
  year         = {2025},
  url          = {https://doi.org/10.48550/arXiv.2510.26692},
  doi          = {10.48550/ARXIV.2510.26692},
  eprinttype   = {arXiv},
  eprint       = {2510.26692},
  bibsource    = {dblp computer science bibliography, https://dblp.org}
}

@inproceedings{peng2023rwkv,
  author       = {Bo Peng and
                  Eric Alcaide and
                  Quentin Anthony and
                  Alon Albalak and
                  Samuel Arcadinho and
                  Stella Biderman and
                  Huanqi Cao and
                  Xin Cheng and
                  Michael Chung and
                  Leon Derczynski and
                  Xingjian Du and
                  Matteo Grella and
                  Kranthi Kiran GV and
                  Xuzheng He and
                  Haowen Hou and
                  Przemyslaw Kazienko and
                  Jan Kocon and
                  Jiaming Kong and
                  Bartlomiej Koptyra and
                  Hayden Lau and
                  Jiaju Lin and
                  Krishna Sri Ipsit Mantri and
                  Ferdinand Mom and
                  Atsushi Saito and
                  Guangyu Song and
                  Xiangru Tang and
                  Johan S. Wind and
                  Stanislaw Wozniak and
                  Zhenyuan Zhang and
                  Qinghua Zhou and
                  Jian Zhu and
                  Rui{-}Jie Zhu},
  editor       = {Houda Bouamor and
                  Juan Pino and
                  Kalika Bali},
  title        = {{RWKV:} Reinventing RNNs for the Transformer Era},
  booktitle    = {Findings of the Association for Computational Linguistics: {EMNLP}
                  2023, Singapore, December 6-10, 2023},
  series       = {Findings of {ACL}},
  volume       = {{EMNLP} 2023},
  pages        = {14048--14077},
  publisher    = {Association for Computational Linguistics},
  year         = {2023},
  url          = {https://doi.org/10.18653/v1/2023.findings-emnlp.936},
  doi          = {10.18653/V1/2023.FINDINGS-EMNLP.936},
  bibsource    = {dblp computer science bibliography, https://dblp.org}
}

@article{qwen2026qsa,
  author       = {Zihan Qiu and
                  Zekun Wang and
                  Xiao Li and
                  Yanpeng Li and
                  Yang Xu and
                  Yixuan Wang and
                  Huaqing Zhang and
                  Rui Men and
                  Bochao Mao and
                  Chengruidong Zhang and
                  Fan Zhou and
                  Hao Luo and
                  Haofeng Huang and
                  Haoran Lian and
                  Haoyan Huang and
                  Hongqing Chen and
                  Jianwei Zhang and
                  Jing Xu and
                  Junjie Wang and
                  Langshi Chen and
                  Liangyu Wang and
                  Linlang Jiang and
                  Man Yuan and
                  Minmin Sun and
                  Peng Jin and
                  Siqi Zhang and
                  Siyu Wang and
                  Xingzhang Ren and
                  Yakai Wang and
                  Yi Zhang and
                  Yiming Dong and
                  Yizhong Cao and
                  Yubo Ma and
                  Yunfei Mao and
                  Bo Zheng and
                  Dayiheng Liu},
  title        = {On the Design of Qwen3.8-Next Architecture: Evaluation, Efficiency,
                  and Training Stability},
  journal      = {CoRR},
  volume       = {abs/2608.30320},
  year         = {2026},
  url          = {https://doi.org/10.48550/arXiv.2608.30320},
  doi          = {10.48550/ARXIV.2608.30320},
  eprinttype   = {arXiv},
  eprint       = {2608.30320},
  bibsource    = {dblp computer science bibliography, https://dblp.org}
}

@inproceedings{bai-etal-2024-longbench,
  author       = {Yushi Bai and
                  Xin Lv and
                  Jiajie Zhang and
                  Hongchang Lyu and
                  Jiankai Tang and
                  Zhidian Huang and
                  Zhengxiao Du and
                  Xiao Liu and
                  Aohan Zeng and
                  Lei Hou and
                  Yuxiao Dong and
                  Jie Tang and
                  Juanzi Li},
  editor       = {Lun{-}Wei Ku and
                  Andre Martins and
                  Vivek Srikumar},
  title        = {LongBench: {A} Bilingual, Multitask Benchmark for Long Context Understanding},
  booktitle    = {Proceedings of the 62nd Annual Meeting of the Association for Computational
                  Linguistics (Volume 1: Long Papers), {ACL} 2024, Bangkok, Thailand,
                  August 11-16, 2024},
  pages        = {3119--3137},
  publisher    = {Association for Computational Linguistics},
  year         = {2024},
  url          = {https://doi.org/10.18653/v1/2024.acl-long.172},
  doi          = {10.18653/V1/2024.ACL-LONG.172},
  bibsource    = {dblp computer science bibliography, https://dblp.org}
}

@inproceedings{
hsieh2024ruler,
title={{RULER}: What{\textquoteright}s the Real Context Size of Your Long-Context Language Models?},
author={Cheng-Ping Hsieh and Simeng Sun and Samuel Kriman and Shantanu Acharya and Dima Rekesh and Fei Jia and Boris Ginsburg},
booktitle={First Conference on Language Modeling},
year={2024},
url={https://openreview.net/forum?id=kIoBbc76Sy}
}

@inproceedings{bai-etal-2025-longbench,
  author       = {Yushi Bai and
                  Shangqing Tu and
                  Jiajie Zhang and
                  Hao Peng and
                  Xiaozhi Wang and
                  Xin Lv and
                  Shulin Cao and
                  Jiazheng Xu and
                  Lei Hou and
                  Yuxiao Dong and
                  Jie Tang and
                  Juanzi Li},
  editor       = {Wanxiang Che and
                  Joyce Nabende and
                  Ekaterina Shutova and
                  Mohammad Taher Pilehvar},
  title        = {LongBench v2: Towards Deeper Understanding and Reasoning on Realistic
                  Long-context Multitasks},
  booktitle    = {Proceedings of the 63rd Annual Meeting of the Association for Computational
                  Linguistics (Volume 1: Long Papers), {ACL} 2025, Vienna, Austria,
                  July 27 - August 1, 2025},
  pages        = {3639--3664},
  publisher    = {Association for Computational Linguistics},
  year         = {2025},
  url          = {https://doi.org/10.18653/v1/2025.acl-long.183},
  doi          = {10.18653/V1/2025.ACL-LONG.183},
  bibsource    = {dblp computer science bibliography, https://dblp.org}
}

@article{glm52026,
  author       = {GLM},
  title        = {{GLM-5:} from Vibe Coding to Agentic Engineering},
  journal      = {CoRR},
  volume       = {abs/2602.15763},
  year         = {2026},
  url          = {https://doi.org/10.48550/arXiv.2602.15763},
  doi          = {10.48550/ARXIV.2602.15763},
  eprinttype   = {arXiv},
  eprint       = {2602.15763},
  bibsource    = {dblp computer science bibliography, https://dblp.org}
}

@article{beltagy2020longformer,
  author       = {Iz Beltagy and
                  Matthew E. Peters and
                  Arman Cohan},
  title        = {Longformer: The Long-Document Transformer},
  journal      = {CoRR},
  volume       = {abs/2004.05150},
  year         = {2020},
  url          = {https://arxiv.org/abs/2004.05150},
  eprinttype   = {arXiv},
  eprint       = {2004.05150},
  bibsource    = {dblp computer science bibliography, https://dblp.org}
}

@inproceedings{zaheer2020bigbird,
  author       = {Manzil Zaheer and
                  Guru Guruganesh and
                  Kumar Avinava Dubey and
                  Joshua Ainslie and
                  Chris Alberti and
                  Santiago Onta{\~{n}}{\'{o}}n and
                  Philip Pham and
                  Anirudh Ravula and
                  Qifan Wang and
                  Li Yang and
                  Amr Ahmed},
  editor       = {Hugo Larochelle and
                  Marc'Aurelio Ranzato and
                  Raia Hadsell and
                  Maria{-}Florina Balcan and
                  Hsuan{-}Tien Lin},
  title        = {Big Bird: Transformers for Longer Sequences},
  booktitle    = {Advances in Neural Information Processing Systems 33: Annual Conference
                  on Neural Information Processing Systems 2020, NeurIPS 2020, December
                  6-12, 2020, virtual},
  year         = {2020},
  url          = {https://proceedings.neurips.cc/paper/2020/hash/c8512d142a2d849725f31a9a7a361ab9-Abstract.html},
  bibsource    = {dblp computer science bibliography, https://dblp.org}
}

@inproceedings{kitaev2020reformer,
  author       = {Nikita Kitaev and
                  Lukasz Kaiser and
                  Anselm Levskaya},
  title        = {Reformer: The Efficient Transformer},
  booktitle    = {8th International Conference on Learning Representations, {ICLR} 2020,
                  Addis Ababa, Ethiopia, April 26-30, 2020},
  publisher    = {OpenReview.net},
  year         = {2020},
  url          = {https://openreview.net/forum?id=rkgNKkHtvB},
  bibsource    = {dblp computer science bibliography, https://dblp.org}
}

@article{roy2021routing,
  author       = {Aurko Roy and
                  Mohammad Saffar and
                  Ashish Vaswani and
                  David Grangier},
  title        = {Efficient Content-Based Sparse Attention with Routing Transformers},
  journal      = {Trans. Assoc. Comput. Linguistics},
  volume       = {9},
  pages        = {53--68},
  year         = {2021},
  url          = {https://doi.org/10.1162/tacl\_a\_00353},
  doi          = {10.1162/TACL\_A\_00353},
  bibsource    = {dblp computer science bibliography, https://dblp.org}
}

@inproceedings{xiao2024streamingllm,
  author       = {Guangxuan Xiao and
                  Yuandong Tian and
                  Beidi Chen and
                  Song Han and
                  Mike Lewis},
  title        = {Efficient Streaming Language Models with Attention Sinks},
  booktitle    = {The Twelfth International Conference on Learning Representations,
                  {ICLR} 2024, Vienna, Austria, May 7-11, 2024},
  publisher    = {OpenReview.net},
  year         = {2024},
  url          = {https://openreview.net/forum?id=NG7sS51zVF},
  bibsource    = {dblp computer science bibliography, https://dblp.org}
}

@inproceedings{xiao2024infllm,
  author       = {Chaojun Xiao and
                  Pengle Zhang and
                  Xu Han and
                  Guangxuan Xiao and
                  Yankai Lin and
                  Zhengyan Zhang and
                  Zhiyuan Liu and
                  Maosong Sun},
  editor       = {Amir Globersons and
                  Lester Mackey and
                  Danielle Belgrave and
                  Angela Fan and
                  Ulrich Paquet and
                  Jakub M. Tomczak and
                  Cheng Zhang},
  title        = {InfLLM: Training-Free Long-Context Extrapolation for LLMs with an
                  Efficient Context Memory},
  booktitle    = {Advances in Neural Information Processing Systems 37: Annual Conference
                  on Neural Information Processing Systems 2024, NeurIPS 2024, Vancouver,
                  BC, Canada, December 10 - 15, 2024},
  year         = {2024},
  url          = {http://papers.nips.cc/paper\_files/paper/2024/hash/d842425e4bf79ba039352da0f658a906-Abstract-Conference.html},
  bibsource    = {dblp computer science bibliography, https://dblp.org}
}

@inproceedings{
zhao2026infllmv2,
title={Inf{LLM}-V2: Dense-Sparse Switchable Attention for Seamless Short-to-Long Adaptation},
author={Weilin Zhao and Zihan Zhou and Zhou su and Chaojun Xiao and Yuxuan Li and Yanghao Li and Yudi Zhang and Weilun Zhao and Zhen Li and Yuxiang Huang and Ao Sun and Xu Han and Zhiyuan Liu},
booktitle={The Fourteenth International Conference on Learning Representations},
year={2026},
url={https://openreview.net/forum?id=ZzF9V0H6Vi}
}

@article{deepseek2025v32,
  author       = {DeepSeek{-}AI},
  title        = {DeepSeek-V3.2: Pushing the Frontier of Open Large Language Models},
  journal      = {CoRR},
  volume       = {abs/2512.02556},
  year         = {2025},
  url          = {https://doi.org/10.48550/arXiv.2512.02556},
  doi          = {10.48550/ARXIV.2512.02556},
  eprinttype   = {arXiv},
  eprint       = {2512.02556},
  bibsource    = {dblp computer science bibliography, https://dblp.org}
}

@article{deepseek2026v4,
  author       = {DeepSeek{-}AI},
  title        = {DeepSeek-V4: Towards Highly Efficient Million-Token Context Intelligence},
  journal      = {CoRR},
  volume       = {abs/2606.19348},
  year         = {2026},
  url          = {https://doi.org/10.48550/arXiv.2606.19348},
  doi          = {10.48550/ARXIV.2606.19348},
  eprinttype   = {arXiv},
  eprint       = {2606.19348},
  bibsource    = {dblp computer science bibliography, https://dblp.org}
}

@inproceedings{yuan2025nsa,
  author       = {Jingyang Yuan and
                  Huazuo Gao and
                  Damai Dai and
                  Junyu Luo and
                  Liang Zhao and
                  Zhengyan Zhang and
                  Zhenda Xie and
                  Yuxing Wei and
                  Lean Wang and
                  Zhiping Xiao and
                  Yuqing Wang and
                  Chong Ruan and
                  Ming Zhang and
                  Wenfeng Liang and
                  Wangding Zeng},
  editor       = {Wanxiang Che and
                  Joyce Nabende and
                  Ekaterina Shutova and
                  Mohammad Taher Pilehvar},
  title        = {Native Sparse Attention: Hardware-Aligned and Natively Trainable Sparse
                  Attention},
  booktitle    = {Proceedings of the 63rd Annual Meeting of the Association for Computational
                  Linguistics (Volume 1: Long Papers), {ACL} 2025, Vienna, Austria,
                  July 27 - August 1, 2025},
  pages        = {23078--23097},
  publisher    = {Association for Computational Linguistics},
  year         = {2025},
  url          = {https://doi.org/10.18653/v1/2025.acl-long.1126},
  doi          = {10.18653/V1/2025.ACL-LONG.1126},
  bibsource    = {dblp computer science bibliography, https://dblp.org}
}

@inproceedings{lu2025moba,
  author       = {Enzhe Lu and
                  Zhejun Jiang and
                  Jingyuan Liu and
                  Yulun Du and
                  Tao Jiang and
                  Chao Hong and
                  Shaowei Liu and
                  Weiran He and
                  Enming Yuan and
                  Yuzhi Wang and
                  Zhiqi Huang and
                  Huan Yuan and
                  Suting Xu and
                  Xinran Xu and
                  Guokun Lai and
                  Yanru Chen and
                  Huabin Zheng and
                  Junjie Yan and
                  Jianlin Su and
                  Yuxin Wu and
                  Yutao Zhang and
                  Zhilin Yang and
                  Xinyu Zhou and
                  Mingxing Zhang and
                  Jiezhong Qiu},
  editor       = {Danielle Belgrave and
                  Cheng Zhang and
                  Laura N. Montoya and
                  Hsuan{-}Tien Lin and
                  Razvan Pascanu and
                  Piotr Koniusz and
                  Marzyeh Ghassemi and
                  Nancy Chen and
                  Iv{\'{a}}n Vladimir Meza Ru{\'{\i}}z and
                  Arturo Loaiza{-}Bonilla},
  title        = {MoBA: Mixture of Block Attention for Long-Context LLMs},
  booktitle    = {Advances in Neural Information Processing Systems 38: Annual Conference
                  on Neural Information Processing Systems 2025, NeurIPS 2025, San Diego,
                  CA, USA, December 2-7, 2025 / Mexico City, Mexico, November 30 - December
                  5, 2025},
  year         = {2025},
  url          = {http://papers.nips.cc/paper\_files/paper/2025/hash/19eae75beed66321d62272e794a9c2ac-Abstract-Conference.html},
  bibsource    = {dblp computer science bibliography, https://dblp.org}
}

@inproceedings{hisa2026,
  title={HISA: Efficient Hierarchical Indexing for Fine-Grained Sparse Attention},
  author={Xu, Yufei and Meng, Fanxu and Jiang, Fan and Wang, Yuxuan and Zhou, Ruijie and Wang, Zhaohui and Wu, Jiexi and Pan, Zhixin and Tang, Xiaojuan and Pei, Wenjie and Liu, Tongxuan and Yin, Di and Sun, Xing and Zhang, Muhan},
  booktitle={Conference on Language Modeling (COLM)},
  year={2026}
}

@misc{deepseekai2026deepseekv41flash,
  title        = {DeepSeek-V4.1-Flash: Pushing the Limits of KV Cache Compression},
  author       = {{DeepSeek-AI}},
  year         = {2026},
  howpublished = {\url{https://huggingface.co/deepseek-ai/DeepSeek-V4.1-Flash}},
}

@article{misa2026,
  author       = {Ruijie Zhou and
                  Fanxu Meng and
                  Yufei Xu and
                  Tongxuan Liu and
                  Guangming Lu and
                  Muhan Zhang and
                  Wenjie Pei},
  title        = {{MISA:} Mixture of Indexer Sparse Attention for Long-Context {LLM}
                  Inference},
  journal      = {CoRR},
  volume       = {abs/2605.07363},
  year         = {2026},
  url          = {https://doi.org/10.48550/arXiv.2605.07363},
  doi          = {10.48550/ARXIV.2605.07363},
  eprinttype   = {arXiv},
  eprint       = {2605.07363},
  bibsource    = {dblp computer science bibliography, https://dblp.org}
}

@article{indexcache2026,
  author       = {Yushi Bai and
                  Qian Dong and
                  Ting Jiang and
                  Xin Lv and
                  Zhengxiao Du and
                  Aohan Zeng and
                  Jie Tang and
                  Juanzi Li},
  title        = {IndexCache: Accelerating Sparse Attention via Cross-Layer Index Reuse},
  journal      = {CoRR},
  volume       = {abs/2603.12201},
  year         = {2026},
  url          = {https://doi.org/10.48550/arXiv.2603.12201},
  doi          = {10.48550/ARXIV.2603.12201},
  eprinttype   = {arXiv},
  eprint       = {2603.12201},
  bibsource    = {dblp computer science bibliography, https://dblp.org}
}

@article{pivot2026,
  author       = {Hong Liu and
                  Yuan Cheng and
                  Lin Niu and
                  Yi Su and
                  Yufei Xue and
                  Anmin Liu and
                  Guanghua Yu and
                  Jianchen Zhu},
  title        = {{PIVOT:} Efficient Query-Group Indexing for Token-Level Sparse Attention},
  journal      = {CoRR},
  volume       = {abs/2607.24593},
  year         = {2026},
  url          = {https://doi.org/10.48550/arXiv.2607.24593},
  doi          = {10.48550/ARXIV.2607.24593},
  eprinttype   = {arXiv},
  eprint       = {2607.24593},
  bibsource    = {dblp computer science bibliography, https://dblp.org}
}

@misc{longcat2026,
      title={LongCat Sparse Attention: Taming the Lightning via Streaming-aware Hierarchical Cross-Layer Indexing}, 
      author={Wen Zan and Jiaqi Zhang and Jianchao Tan and Hong Liu and Cunguang Wang and Xiang Li and Duyue Ma and Guanyu Wu and Yifan Lu and Fengcun Li and Yerui Sun and Peng Pei and Yuchen Xie and Xunliang Cai},
      year={2026},
      eprint={2608.01662},
      archivePrefix={arXiv},
      primaryClass={cs.AI},
      url={https://arxiv.org/abs/2608.01662}, 
}

@misc{eval-harness,
  author       = {Gao, Leo and Tow, Jonathan and Abbasi, Baber and Biderman, Stella and Black, Sid and DiPofi, Anthony and Foster, Charles and Golding, Laurence and Hsu, Jeffrey and Le Noac'h, Alain and Li, Haonan and McDonell, Kyle and Muennighoff, Niklas and Ociepa, Chris and Phang, Jason and Reynolds, Laria and Schoelkopf, Hailey and Skowron, Aviya and Sutawika, Lintang and Tang, Eric and Thite, Anish and Wang, Ben and Wang, Kevin and Zou, Andy},
  title        = {The Language Model Evaluation Harness},
  month        = 07,
  year         = 2024,
  publisher    = {Zenodo},
  version      = {v0.4.3},
  doi          = {10.5281/zenodo.12608602},
  url          = {https://zenodo.org/records/12608602}
}

@inproceedings{vllm,
  title     = {Efficient Memory Management for Large Language Model Serving with PagedAttention},
  author    = {Woosuk Kwon and Zhuohan Li and Siyuan Zhuang and Ying Sheng
               and Lianmin Zheng and Cody Hao Yu and Joseph E. Gonzalez
               and Hao Zhang and Ion Stoica},
  booktitle = {Proceedings of the ACM SIGOPS 29th Symposium on Operating Systems Principles},
  year      = {2023}
}

@inproceedings{tillet2019triton,
  author       = {Philippe Tillet and
                  Hsiang{-}Tsung Kung and
                  David D. Cox},
  editor       = {Tim Mattson and
                  Abdullah Muzahid and
                  Armando Solar{-}Lezama},
  title        = {Triton: an intermediate language and compiler for tiled neural network
                  computations},
  booktitle    = {Proceedings of the 3rd {ACM} {SIGPLAN} International Workshop on Machine
                  Learning and Programming Languages, MAPL@PLDI 2019, Phoenix, AZ, USA,
                  June 22, 2019},
  pages        = {10--19},
  publisher    = {{ACM}},
  year         = {2019},
  url          = {https://doi.org/10.1145/3315508.3329973},
  doi          = {10.1145/3315508.3329973},
  bibsource    = {dblp computer science bibliography, https://dblp.org}
}

@article{zhao2026lisa,
  author       = {Yu Zhao and
                  Zekun Zhang and
                  Fan Jiang and
                  Bo Zeng and
                  Linlong Xu and
                  Shimin Shan and
                  Yu Liu and
                  Longyue Wang and
                  Weihua Luo},
  title        = {{LISA:} Linear-Indexed Sparse Attention for Efficient Long-Context
                  Reasoning},
  journal      = {CoRR},
  volume       = {abs/2607.19358},
  year         = {2026},
  url          = {https://doi.org/10.48550/arXiv.2607.19358},
  doi          = {10.48550/ARXIV.2607.19358},
  eprinttype   = {arXiv},
  eprint       = {2607.19358},
  bibsource    = {dblp computer science bibliography, https://dblp.org}
}

@misc{tencent2026hy4,
  author = {{Tencent Hy Team}},
  title  = {Hy4 preview},
  year   = {2026},
  note   = {Official model release and technical documentation},
  url    = {https://github.com/Tencent-Hunyuan/Hy4-preview}
}

@article{hu2026hils,
  author       = {Xiang Hu and
                  Xinyu Wei and
                  Hao Gu and
                  Minshen Zhang and
                  Tian Liang and
                  Huayang Li and
                  Lei Zhu and
                  Yan Wang and
                  Sirui Han and
                  Yushi Bai and
                  Kewei Tu and
                  Haitao Mi and
                  Leo Liang},
  title        = {Hierarchical Sparse Attention Done Right: Toward Infinite Context
                  Modeling},
  journal      = {CoRR},
  volume       = {abs/2607.02980},
  year         = {2026},
  url          = {https://doi.org/10.48550/arXiv.2607.02980},
  doi          = {10.48550/ARXIV.2607.02980},
  eprinttype   = {arXiv},
  eprint       = {2607.02980},
  bibsource    = {dblp computer science bibliography, https://dblp.org}
}

@inproceedings{shi2026robsa,
  author       = {Xinyu Shi and
                  Kairong Luo and
                  Zhen Zheng and
                  Wenguang Chen},
  editor       = {Maria Liakata and
                  Viviane P. Moreira and
                  Jiajun Zhang and
                  David Jurgens},
  title        = {RoBSA: RoPE-based Blockwise Sparse Multi-head Latent Attention},
  booktitle    = {Proceedings of the 64th Annual Meeting of the Association for Computational
                  Linguistics (Volume 1: Long Papers), {ACL} 2026, San Diego, California,
                  United States, July 2-7, 2026},
  pages        = {1028--1044},
  publisher    = {Association for Computational Linguistics},
  year         = {2026},
  url          = {https://doi.org/10.18653/v1/2026.acl-long.46},
  doi          = {10.18653/V1/2026.ACL-LONG.46},
  bibsource    = {dblp computer science bibliography, https://dblp.org}
}

\clearpage
\appendix
\section{Related Work}
\label{app:related-work}

\paragraph{Sparse attention.}
Longformer and BigBird combine local attention with sparse global or random
connections \citep{beltagy2020longformer,zaheer2020bigbird}. Reformer and
Routing Transformer perform content-dependent routing via locality-sensitive
hashing or online clustering \citep{kitaev2020reformer,roy2021routing}.
StreamingLLM retains attention sinks and a recent-token window for
bounded-memory streaming \citep{xiao2024streamingllm}, while InfLLM retrieves
blocks from an auxiliary context memory \citep{xiao2024infllm}. 
RoBSA takes
a training-free approach for MLA, using RoPE-only attention scores as a
lightweight proxy for block selection before exact sparse attention
\citep{shi2026robsa}. 
More recent
sparse-attention systems include Native Sparse Attention
\citep{yuan2025nsa}, MoBA \citep{lu2025moba}, InfLLM-V2
\citep{zhao2026infllmv2}, and HiLS-Attention \citep{hu2026hils}.  DeepSeek-V3.2 introduces DeepSeek Sparse Attention and
its multi-head ReLU Lightning Indexer \citep{deepseek2025v32}; DeepSeek-V4
applies the indexer over compressed entries in CSA \citep{deepseek2026v4},
and GLM-5 adopts a related learned indexing paradigm \citep{glm52026}. LISA
combines a trainable linear-attention branch with sparse self-attention whose
tokens are selected by a learned multi-head ReLU Indexer
\citep{zhao2026lisa}. Despite the similar terminology, its linear component
is an attention branch rather than a linearization of the Indexer itself.

\paragraph{Indexer acceleration.}
Recent work specifically targets the cost of learned sparse-attention
indexing. HISA reduces the key axis through hierarchical block filtering
before token-level refinement \citep{hisa2026}, while MISA reduces the head
axis by routing each query to a subset of indexer heads and additionally
studies hierarchical re-ranking \citep{misa2026}. IndexCache reuses selected
indices across layers \citep{indexcache2026}; PIVOT amortizes prefix traversal
across nearby queries and optionally performs per-query refinement
\citep{pivot2026}; and LongCat Sparse Attention combines hierarchical
selection, cross-layer reuse, and a streaming-oriented memory layout
\citep{longcat2026}. In a concurrent release, DeepSeek-V4.1 introduced CSA2, which further
combines these axes by sharing Indexer keys and Top-$K$ selections across
layers and restricting Reindex operations to a hierarchical candidate pool
\citep{deepseekai2026deepseekv41flash}.

\rev{\paragraph{Linear attention.}
Linear Transformer and Performer use algebraic reassociation to aggregate
key--value contributions across tokens within each head, computing attention
outputs with linear sequence-length complexity
\citep{katharopoulos2020transformers,choromanski2021performers}. RWKV combines parallelizable training with recurrent inference through
a linear-attention formulation \citep{peng2023rwkv}. Gated DeltaNet combines gating with delta-rule updates to maintain a
fixed-size recurrent memory \citep{yang2025gated}. Hybrid architectures such as Kimi Linear combine recurrent Kimi Delta
Attention with MLA layers \citep{kimi2025linear}.
Linear Indexer instead folds weighted query vectors across heads while
retaining an explicit score for each candidate key. It leaves the main
attention operator unchanged and retrieves Top-$K$ indices, which are
not directly available from the aggregated state used by these methods.}

\section{A Stylized Toy Model for ReLU-Induced Correlation}
\label{app:null-proof}

The following result is a deliberately stylized thought experiment rather than
a probabilistic model of the trained indexer. Its purpose is to show that the
ReLU decomposition intrinsically favors correlation with the signed linear
component when the attention score is Gaussian random initialized.

\begin{proposition}[Linear dominance in a symmetric toy model]
\label{prop:relu-null}
Let $x_1,\ldots,x_H$ be independent random variables with zero mean,
symmetric distributions, and finite second moments. Let
$w_1,\ldots,w_H$ be deterministic coefficients, and define
\begin{equation}
  I=\sum_{h=1}^{H}w_h\relu(x_h),\qquad
  L=\sum_{h=1}^{H}w_hx_h,\qquad
  A=\sum_{h=1}^{H}w_h|x_h|.
  \label{eq:null-components}
\end{equation}
Assume $\operatorname{Var}(L)>0$ and $\operatorname{Var}(A)>0$. Then
\begin{equation}
  I=\frac{L+A}{2},
  \qquad
  \operatorname{Cov}(L,A)=0,
  \label{eq:null-orthogonality}
\end{equation}
and
\begin{align}
  \operatorname{Corr}(I,L)
  &=
  \sqrt{
    \frac{\operatorname{Var}(L)}
         {\operatorname{Var}(L)+\operatorname{Var}(A)}
  },
  \label{eq:null-corr-linear}\\
  \operatorname{Corr}(I,A)
  &=
  \sqrt{
    \frac{\operatorname{Var}(A)}
         {\operatorname{Var}(L)+\operatorname{Var}(A)}
  }.
  \label{eq:null-corr-absolute}
\end{align}
Moreover,
\begin{equation}
  \operatorname{Corr}(I,L)
  > \frac{1}{\sqrt2} >
  \operatorname{Corr}(I,A).
  \label{eq:null-linear-dominates}
\end{equation}
\end{proposition}

\begin{proof}
The identity
\[
  \relu(x)=\frac{x+|x|}{2}
\]
immediately gives $I=(L+A)/2$.

Because the distribution of each $x_h$ is symmetric,
$x_h|x_h|$ is an odd function and therefore
\begin{equation*}
  \mathbb{E}[x_h|x_h|]=0.
\end{equation*}
Since $\mathbb{E}[x_h]=0$, this implies
\begin{equation*}
  \operatorname{Cov}(x_h,|x_h|)=0.
\end{equation*}
For $h\neq h'$, independence and $\mathbb{E}[x_h]=0$ give
\begin{equation*}
  \operatorname{Cov}(x_h,|x_{h'}|)=0.
\end{equation*}
Hence
\begin{align*}
  \operatorname{Cov}(L,A)
  &=
  \sum_{h=1}^{H}\sum_{h'=1}^{H}
  w_hw_{h'}\operatorname{Cov}(x_h,|x_{h'}|)=0.
\end{align*}

Using $I=(L+A)/2$ and $\operatorname{Cov}(L,A)=0$, we obtain
\begin{align*}
  \operatorname{Var}(I)
  &=
  \frac{1}{4}
  \left(
    \operatorname{Var}(L)+\operatorname{Var}(A)
  \right),\\
  \operatorname{Cov}(I,L)
  &=\frac{1}{2}\operatorname{Var}(L),\\
  \operatorname{Cov}(I,A)
  &=\frac{1}{2}\operatorname{Var}(A).
\end{align*}
Substituting these identities into the definition of correlation yields
\cref{eq:null-corr-linear,eq:null-corr-absolute}.

It remains to compare the two component variances. Independence gives
\begin{align*}
  \operatorname{Var}(L)
  &=
  \sum_{h=1}^{H}w_h^2\operatorname{Var}(x_h),\\
  \operatorname{Var}(A)
  &=
  \sum_{h=1}^{H}w_h^2\operatorname{Var}(|x_h|).
\end{align*}
For each $h$,
\begin{align*}
  \operatorname{Var}(|x_h|)
  &=
  \mathbb{E}[x_h^2]
  -\mathbb{E}[|x_h|]^2\le
  \mathbb{E}[x_h^2]
  =
  \operatorname{Var}(x_h),
\end{align*}
with strict inequality whenever $\operatorname{Var}(x_h)>0$.
Since $\operatorname{Var}(L)>0$, at least one term with $w_h\neq0$
has positive variance. Hence
\[
  \operatorname{Var}(A)<\operatorname{Var}(L).
\]
Together with
\cref{eq:null-corr-linear,eq:null-corr-absolute}, this immediately implies
\[
  \operatorname{Corr}(I,A)
  < \frac{1}{\sqrt{2}}
  < \operatorname{Corr}(I,L).
\]
\end{proof}

\paragraph{Gaussian special case.}
If each $x_h$ is zero-mean Gaussian, not necessarily with the same variance,
then
\begin{equation*}
  \operatorname{Var}(|x_h|)
  =
  \left(1-\frac{2}{\pi}\right)
  \operatorname{Var}(x_h).
\end{equation*}
Consequently,
\begin{equation*}
  \operatorname{Var}(A)
  =
  \left(1-\frac{2}{\pi}\right)
  \operatorname{Var}(L),
\end{equation*}
and the two correlations are exactly
\begin{align*}
  \operatorname{Corr}(I,L)
  &=
  \sqrt{\frac{\pi}{2(\pi-1)}}
  \approx 0.856,\\
  \operatorname{Corr}(I,A)
  &=
  \sqrt{\frac{\pi-2}{2(\pi-1)}}
  \approx 0.516.
\end{align*}
Thus, even in an untrained Gaussian random initialization, the exact ReLU score is substantially
more correlated with its signed linear component than with its nonlinear
absolute-value component.

\section{Capture Datasets and Protocol}
\label{app:capture-protocol}

\subsection{Pilot capture}
\label{app:pilot-capture}

The main mechanistic analysis uses six 64K prompts constructed from
non-synthetic LongBench tasks~\citep{bai-etal-2024-longbench}:
\texttt{narrativeqa}, \texttt{qasper}, \texttt{qmsum},
\texttt{multi\_news}, \texttt{hotpotqa}, and \texttt{repobench-p}.
These tasks cover narrative text, scientific documents, meetings, news,
multi-document question answering, and repository-level code. For each task,
records are deterministically shuffled and concatenated without replacement
until reaching 65,536 model tokens. We use neither repeated documents nor
synthetic padding.

Each prompt contributes 128 causal query positions from the second half of
the context. The samples combine broad coverage of $[32\mathrm{K},64\mathrm{K})$ with
denser sampling near the context tail, 4-token CSA compression boundaries,
and 128-token Heavily Compressed Attention (HCA) compression boundaries. Restricting queries to the second half ensures
that every sampled row observes at least 8,192 compressed entries under the
V4 compression ratio of four, so Top-$512$ retrieval statistics are well
defined throughout.

\subsection{Capture inventory}
\label{app:capture-inventory}

Beyond the pilot set, we construct additional captures to test generalization
across domains, context lengths, checkpoints, and indexer architectures.
\Cref{tab:capture-inventory} summarizes the capture sets used in the paper.

The Diverse set spans 12 domains from LongBench~\citep{bai-etal-2024-longbench} covering books, scientific papers, meetings,
news, Wikipedia QA, government reports, dialogue, Chinese QA, Chinese legal
text, code completion, repository-level code, and mathematics. Prompts are
constructed independently at each context length using the same
non-repeated-record principle as the pilot. The V3.2 capture uses the same
domain and length grid but records all 61 token-level DSA indexer layers with
native retrieval budget $K=2048$. \rev{We additionally extend this capture to 128K across all 12 domains using the same capture protocol, yielding 732 additional layer–prompt files.} The Base capture reruns the pilot prompts
under the V4-Flash-Base checkpoint using the same capture configuration.
The V4.1 capture uses the same 12 domains at 64K context and records all
eight CSA2 scorer layers with native budget $K=512$: four full-scan
source layers, including the candidate-source layer L20, and four
hierarchical reindex layers. \rev{The QSA capture uses Qwen3.8-Flash-Next on the same 12 domains at 64K,
with prompts constructed using its own tokenizer. We record 128 query rows
per prompt across all 12 QSA layers, with native budget $K=512$ blocks
and four tokens per block.}

\subsection{Inference and captured tensors}
\label{app:capture-inference}

V4 captures are collected with tensor parallelism eight, eager execution,
FP8 MLA KV cache, and prefix caching disabled. DeepSeek-V4.1-Flash captures
use a separate vLLM build at commit \texttt{c9d909e802a3}, which provides
native V4.1 support. We add non-intrusive hooks only to export CSA2
intermediate states; they do not modify model computation or retrieval
decisions. For every sampled query and indexer layer, we record the pre- and post-RoPE indexer queries, the 64
query-dependent head weights, the valid post-RoPE indexer-key cache, and the
production nonlinear indexer scores and Top-$512$ indices. All analyses
restrict both exact and linear scores to the same causal valid-key range.
The pilot capture therefore contains
$
    6\times128\times21=16{,}128
$
query--layer instances.

\rev{QSA captures use vLLM 0.33.0 with tensor parallelism eight, eager execution,
BF16 indexer queries and keys, 8,192-token prefill chunks, and prefix caching
disabled. We retain the four-head queries, shared compressed keys,
production nonlinear scores, native Top-$512$ block indices, and visible-block
counts. No head weights are recorded because the QSA scorer has none.}

Attention-fidelity analysis uses the same 12 prompts as the 64K slice
of the Diverse set, with 32 causal query rows per prompt. For these rows, we
additionally retain the attention states required to reconstruct the exact and
Linear-Indexer CSA outputs. Generalization statistics in Appendix~\ref{app:generalization} use the same query-sampling protocol across
domains, lengths, and models.

\begin{table*}[t]
  \centering
  \footnotesize
  \setlength{\tabcolsep}{3.5pt}
  \caption{
  Capture sets used in this paper. \rev{``Captures'' counts layer $\times$ prompt pairs}, each containing the sampled query rows. The 64K Diverse prompts are also used for attention-fidelity analysis.
  }
  \label{tab:capture-inventory}
  \begin{tabular}{llllrll}
    \toprule
    Set & Model & Prompts & Lengths & Layers & \rev{Captures} & Role \\
    \midrule
    Pilot
      & V4-Flash-0731
      & 6 LongBench tasks
      & 64K
      & 21
      & 126
      & Main analysis \\
    Diverse
      & V4-Flash-0731
      & 12 domains
      & 4K--64K
      & 21
      & 1{,}260
      & Generalization; fidelity \\
    Base
      & V4-Flash-Base
      & Pilot 6
      & 64K
      & 21
      & 126
      & Checkpoint \\
    V3.2
      & DeepSeek-V3.2
      & 12 domains
      & 4K--\rev{128K}
      & 61
      & \rev{4{,}392}
      & Cross-model \\
    V4.1 & V4.1-Flash & 12 domains & 64K & 8 & 96 & Cross-model \\
    \rev{QSA} & \rev{Qwen3.8-Flash-Next} & \rev{12 domains} & \rev{64K} & \rev{12} & \rev{144} & \rev{Cross-family} \\
    \bottomrule
  \end{tabular}
\end{table*}

\section{Additional Mechanism Evidence}
\label{app:mechanism-evidence}
\subsection{Weight-pairing intervention, per layer}
\label{app:rand-w}

\begin{figure}[h]
  \centering
  \includegraphics[width=0.88\linewidth]{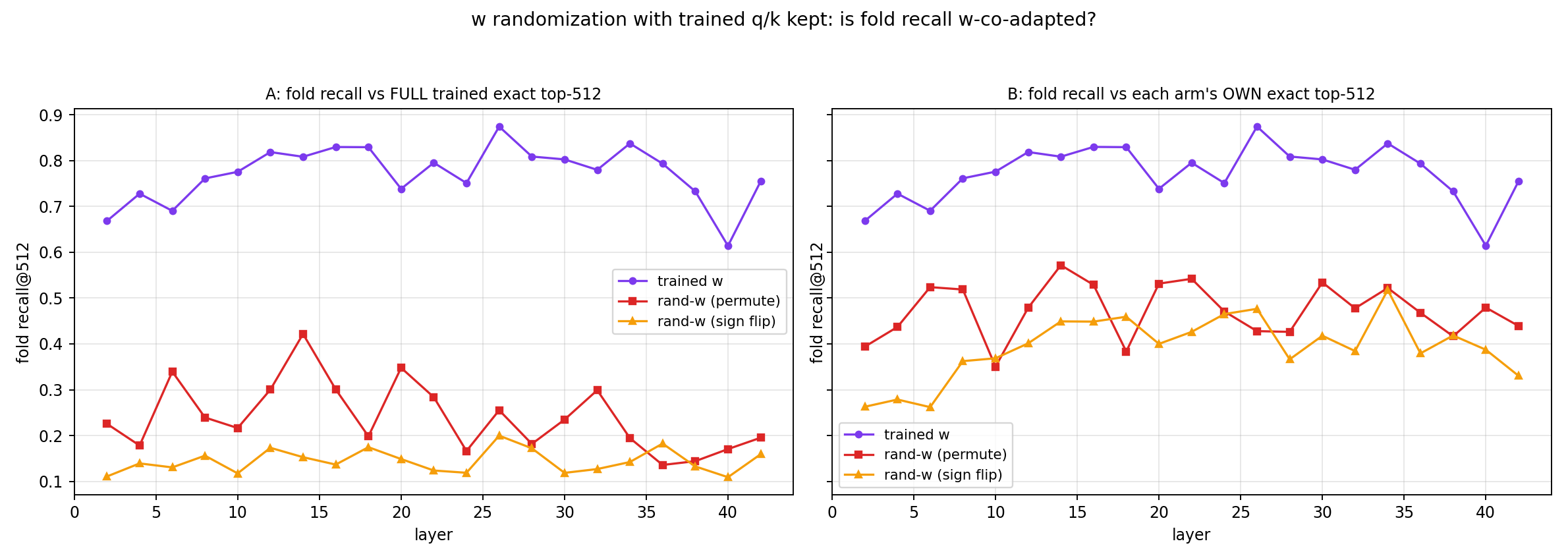}
  \caption{The intervention of \cref{sec:weight-pairing} resolved per layer.
  Trained $q$ and $k$ are kept intact, preserving the key geometry and the
PD/ND sign structure; only the learned head--weight pairing is destroyed.
  Left is the task target, right each arm's own exact score. The collapse is
  uniform across layers, so it is not driven by a few unusual layers.}
  \label{fig:rand-w}
\end{figure}

To test whether the learned head--weight pairing is necessary for high linear retrieval fidelity, we
keep the trained $q$ and $k$ fixed and perturb only $w$. We consider two
controls: permuting weights across heads, which preserves the per-query weight
multiset, and randomizing weight signs while preserving $|w|$. The left panel
of Fig.~\ref{fig:rand-w} evaluates each perturbed linear score against the original trained
Top-$512$, while the right panel evaluates it against the nonlinear indexer
formed with the same perturbed weights.

Destroying the pairing sharply degrades linear retrieval under both criteria. Mean
task recall falls from $0.771$ to approximately $0.24$ under weight
permutation and $0.14$ under sign randomization; even against each perturbed
arm's own nonlinear target, recall remains only about $0.47$ and $0.39$.
The degradation occurs across essentially all layers. Thus, stable head signs alone are insufficient: high linear retrieval fidelity
depends on how the learned query-dependent weights align oppositely oriented heads.
\begin{figure*}[t]
    \centering
    \includegraphics[width=\textwidth]
    {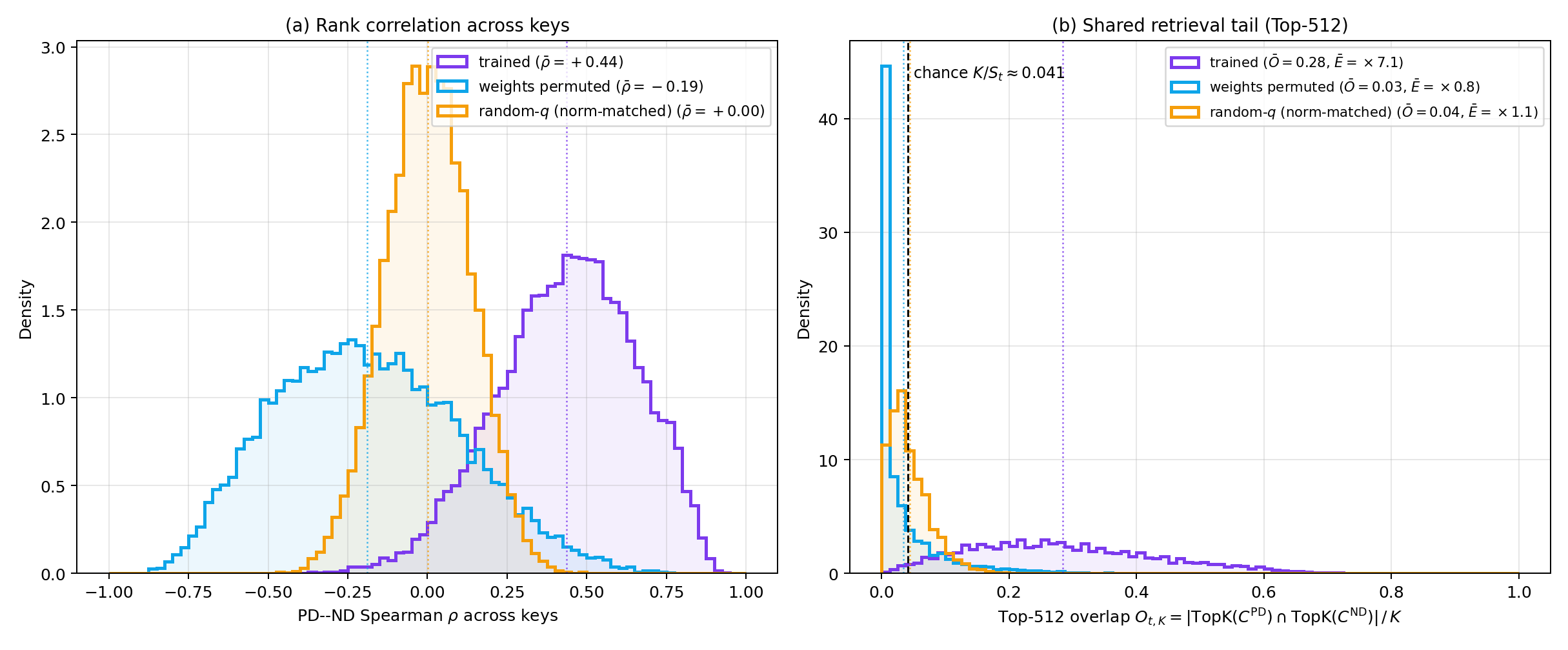}
    \caption{
    Agreement between PD and ND contributions.
    \textbf{(a)} Per-query Spearman rank correlations over valid keys.
    \textbf{(b)} Overlap between the selected PD and ND
    Top-$512$ sets. The black dashed line marks the approximate random selection overlap,
    and colored dotted lines mark distribution means.
    }
    \label{fig:pd-nd-rank-tail}
\end{figure*}

\subsection{PD--ND contribution agreement}
\label{app:pd-nd-alignment}

This appendix specifies the metrics and controls used in
Fig.~\ref{fig:group-contributions} and Fig.~\ref{fig:pd-nd-rank-tail}. PD and ND identities are fixed using the
overall positivity rate defined in Sec.~\ref{sec:sign-stable-heads} and are not recomputed for individual queries.
We suppress the layer index below.

For each query $t$ and group $G\in\{\mathrm{PD},\mathrm{ND}\}$, define
\begin{equation*}
v_t^G \coloneqq \sum_{h\in G}w_{t,h}q_{t,h},
\qquad
C_{t,s}^G \coloneqq (v_t^G)^\top k_s
= \sum_{h\in G}w_{t,h}q_{t,h}^{\top}k_s.
\label{eq:app-group-contributions}
\end{equation*}
All statistics are computed independently for each query--layer instance
over its $S_t$ valid compressed keys. The evaluation contains
$6 \text{ prompts}\times21\text{ CSA layers}\times128\text{ sampled queries}=16{,}128$ such instances.

\paragraph{Score correlation.}
For each query, we compute the Pearson correlation between the PD and ND
contributions across valid keys:
\[
r_t
=
\operatorname{Corr}_{s}
\left(C_{t,s}^{\mathrm{PD}},C_{t,s}^{\mathrm{ND}}\right).
\]

In Fig.~\ref{fig:group-contributions}(a), the displayed query--layer instance is chosen mechanically as the one whose $r_t$ is closest to the global median. Red points indicate the Top-$512$ key entries selected by the exact nonlinear Indexer.

\paragraph{Rank correlation and Top-K overlap.}
We additionally compute
\begin{equation*}
\rho_t
=
\operatorname{Spearman}_{s}
\left(C_{t,s}^{\mathrm{PD}},C_{t,s}^{\mathrm{ND}}\right)
\label{eq:app-pd-nd-spearman}
\end{equation*}
and, for $K=512$,
\begin{equation*}
O_{t,K}
=
\frac{
\left|
\operatorname{TopK}(C_t^{\mathrm{PD}})
\cap
\operatorname{TopK}(C_t^{\mathrm{ND}})
\right|
}{K},
\qquad
E_{t,K}
=
\frac{O_{t,K}}{K/S_t}.
\label{eq:app-pd-nd-tail}
\end{equation*}
Here, $O_{t,K}$ is the observed Top-$K$ overlap, while $K/S_t$ is the
expected overlap for two independent random Top-$K$ sets. Thus,
$E_{t,K}$ measures how many times the observed overlap exceeds the random
expectation: $E_{t,K}=1$ corresponds to chance level. Because the number of valid keys $S_t$ varies across queries, the random
overlap baseline $K/S_t$ also varies. We therefore compute
$E_{t,K}=O_{t,K}/(K/S_t)$ separately for each query and then average
$E_{t,K}$ across queries.

\paragraph{Controls.}
The weight-permutation control follows Appendix~\ref{app:rand-w}.
For the random query-direction baseline, each trained query is replaced by a
norm-matched isotropic random direction while keeping the trained weights, keys, and PD/ND assignments fixed.

\subsection{\rev{Mixed-sign heads}}
\label{app:mid-heads}

\rev{We extend the PD/ND analysis to mixed-sign (MID) heads.
We selectively remove ReLU from one head group while leaving the
remaining groups unchanged, and measure Top-$512$ recall against
the Exact Indexer.}

\begin{table}[ht]
  \centering
  \small
  \caption{
  \rev{Group-wise ReLU removal on the 12-domain, 64K V4 captures.
  Each intervention linearizes only the indicated heads.}
  }
  \label{tab:mid-head-intervention}
  \begin{tabular}{lc}
    \toprule
    Heads with ReLU removed & Top-$512$ recall \\
    \midrule
    None      & $100.00\%$ \\
    PD only   & $99.18\%$  \\
    ND only   & $83.70\%$  \\
    MID only  & $88.01\%$  \\
    All heads & $80.95\%$  \\
    \bottomrule
  \end{tabular}
\end{table}

\rev{\Cref{tab:mid-head-intervention} shows that linearizing PD heads
has little effect on retrieval, whereas ND heads produce the largest
single-group recall loss. MID heads also contribute to retrieval
differences: linearizing them alone reduces recall by $11.99$ percentage points. These intervention effects are not additive,
since the groups jointly determine the final key ranking.}

\rev{MID heads also exhibit the learned weight--sign pairing.
For each MID head, we compare the sign of its mean weight with
its majority activation sign. Opposite signs occur in $64.37\%$
of cases, compared with $54.34\%$ under random within-group
pairing. Thus, the pairing pattern extends beyond the
predominantly positive and negative heads examined in the
main text.}

\section{Generalization of Linear Retrieval and Learned Structure}
\label{app:generalization}

This appendix tests whether the linear retrieval behavior and learned
structure identified in \cref{sec:analysis} persist across domains, context lengths, checkpoints, and models. All capture sets are documented in Appendix~\ref{app:capture-protocol}. To characterize the learned structural patterns identified above, we compute
the following six statistics for each capture file on a fixed random 32-row subset
of the 128 captured query rows, and then average them across files.

First, \emph{direct linear recall} measures how much of the exact Top-$K$ set
is recovered by the linear Top-$K$:
\[
R_{\mathrm{direct}}
=
\frac{
\left|
\operatorname{TopK}(L_t)
\cap
\operatorname{TopK}(I_t)
\right|
}{K}.
\]
Second, \emph{key concentration}
\[
C_{\mathrm{cone}}
=
\Pr\nolimits_s\!\left[k_s^\top\mu_k>0\right]
\]
measures the fraction of keys lying in the positive half-space defined by
their mean direction $\mu_k$.

Third, we measure how strongly a head's alignment with the mean key direction
predicts the sign of its query--key products. Let
\[
a_h=\mathbb{E}_t\!\left[\cos(q_{t,h},\mu_k)\right],
\qquad
p_h=\Pr\nolimits_{t,s}\!\left(q_{t,h}^{\top}k_s>0\right),
\]
and report their Pearson correlation $\rho_{a,p}$ across heads.

Fourth, we report the fraction of heads classified as PD or ND,
\[
P_{\mathrm{PD/ND}}
=
\Pr\nolimits_h\!\left[p_h<0.1\ \text{or}\ p_h>0.9\right].
\]

Fifth, \emph{opposite weight signs} measures how often the learned weight sign
opposes the dominant query--key product sign among PD/ND heads:
\[
A_{\mathrm{wp}}
=
\Pr\nolimits_h\!\left[
\operatorname{sign}(\widetilde w_h)
=
-\operatorname{sign}(2p_h-1)
\,\middle|\,
h\in\mathrm{PD}\cup\mathrm{ND}
\right],
\qquad
\widetilde w_h
=
\frac{\mathbb{E}_t[w_{t,h}]}
     {\mathbb{E}_t[|w_{t,h}|]}.
\]

Finally, we measure whether PD and ND contributions rank keys similarly using
their mean per-query Spearman correlation,
\[
\rho_{\mathrm{PD,ND}}
=
\mathbb{E}_t\!\left[
\operatorname{Spearman}_s
\left(C_{t,s}^{\mathrm{PD}},C_{t,s}^{\mathrm{ND}}\right)
\right].
\]
PD/ND labels use the same thresholds as in
\cref{sec:sign-stable-heads}. Every generalization experiment below reports
this same set of six statistics.

\subsection{Domains and context lengths}
\label{app:gen-domains}

\begin{table}[h]
  \centering
  \caption{Mechanism signatures by context length on V4, each cell averaged
  over 12 domains and 21 CSA layers.}
  \label{tab:v4-length}
  \small
  \begin{tabular}{lrrrrr}
    \toprule
    Length & 4K & 8K & 16K & 32K & 64K \\
    \midrule
    $R_{\mathrm{direct}}$ & 0.933 & 0.877 & 0.850 & 0.821 & 0.809 \\
    $C_{\mathrm{cone}}$ & 0.9975 & 0.9985 & 0.9990 & 0.9993 & 0.9996 \\
    $\rho_{a,p}$ & 0.949 & 0.948 & 0.948 & 0.951 & 0.952 \\
    $P_{\mathrm{PD/ND}}$ & 0.450 & 0.449 & 0.441 & 0.441 & 0.440 \\
    $A_{\mathrm{wp}}$ & 0.692 & 0.744 & 0.779 & 0.807 & 0.818 \\
    $\rho_{\mathrm{PD,ND}}$ & +0.291 & +0.319 & +0.364 & +0.396 & +0.408 \\
    \bottomrule
  \end{tabular}
\end{table}

\Cref{tab:v4-length} separates two trends that a recall-only view conflates.
Direct recall decreases smoothly with length ($0.933\to0.809$), yet the
learned structural patterns either remain stable (key concentration,
axis--sign correlation, PD/ND fraction) or strengthen (opposite weight signs
$+0.13$, PD--ND rank correlation $+0.12$). This is consistent with a harder
retrieval problem at longer contexts---more candidates must be ranked for each
query---rather than a weakening of the learned structure.

\begin{figure}[h]
  \centering
  \includegraphics[width=0.72\linewidth]{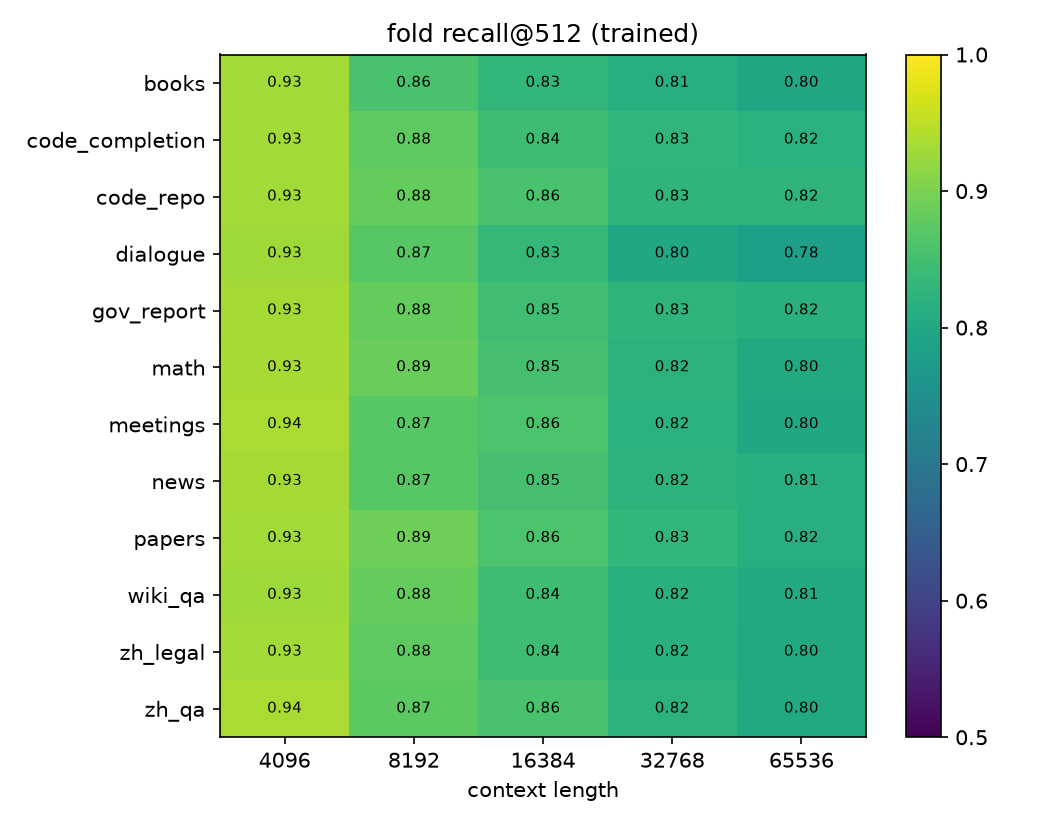}
  \caption{
Direct linear Top-$512$ recall by domain and context length on V4, averaged
over 21 CSA layers. Variation is dominated by context length; within each
length, the 12 domains differ by at most $0.04$.
}
  \label{fig:v4-heatmap}
\end{figure}

\begin{figure*}[h]
    \centering
    \includegraphics[width=\textwidth]{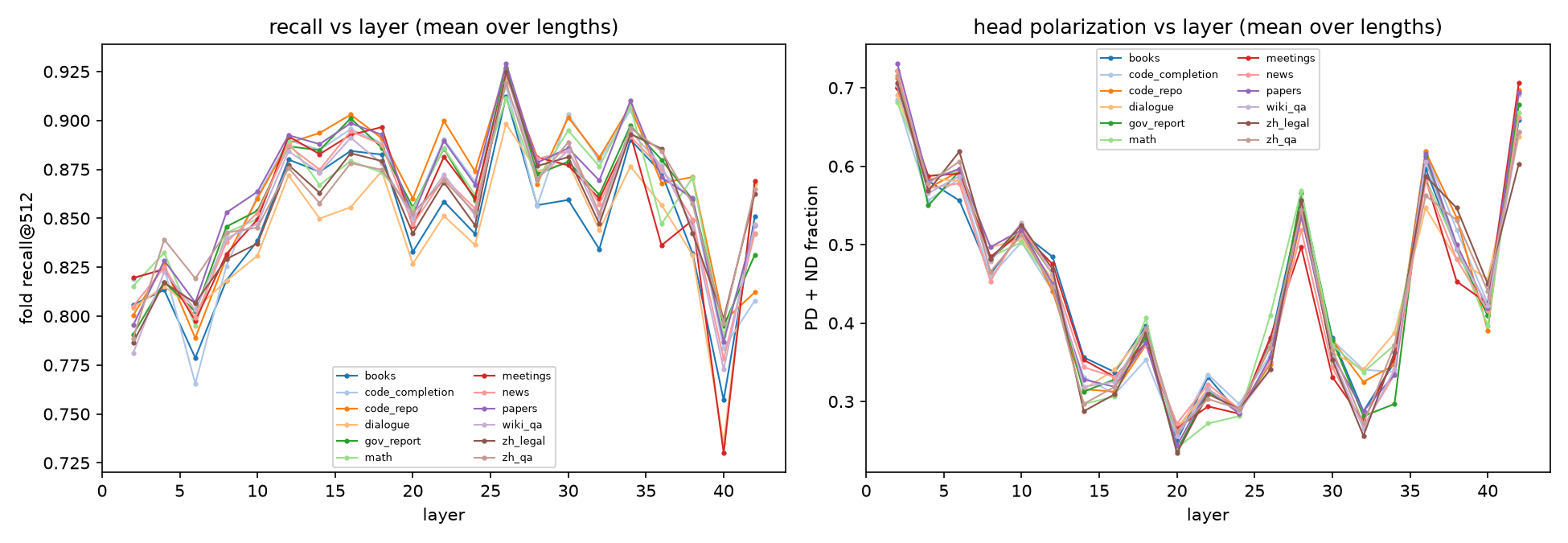}
    \caption{
    Layer-wise consistency across domains on V4, averaged over context lengths.
    \textbf{(a)} Direct linear Top-$512$ recall.
    \textbf{(b)} Fraction of PD/ND heads.
    Across both metrics, the 12 domains follow similar layer-wise profiles
    despite substantial variation across layers.
    }
    \label{fig:v4-domain-layer}
\end{figure*}

Figure~\ref{fig:v4-heatmap} further shows that this trend is consistent
across domains: at any fixed length, the 12 domains differ by at most $0.04$ in direct Top-$512$ recall. Figure~\ref{fig:v4-domain-layer} provides a complementary layer-wise view.
Despite substantial variation across layers, the 12 domains follow highly
similar profiles for both direct linear recall and the PD/ND-head fraction,
indicating that these patterns are not driven by a small subset of domains.

\subsection{The learned structure precedes post-training}
\label{app:checkpoint}

\begin{table}[h]
  \centering
  \caption{Mechanism signatures across V4-Flash checkpoints, computed on the six matched 64K prompts.}
  \label{tab:checkpoint}
  \small
  \begin{tabular}{lcc}
    \toprule
    Signature & Base & 0731 \\
    \midrule
    $R_{\mathrm{direct}}$ & 0.782 & 0.770 \\
    $C_{\mathrm{cone}}$ & 0.9999 & 0.9996 \\
    $\rho_{a,p}$ & 0.953 & 0.955 \\
    $P_{\mathrm{PD/ND}}$ & 0.466 & 0.451 \\
    $A_{\mathrm{wp}}$ & 0.760 & 0.820 \\
    $\rho_{\mathrm{PD,ND}}$ & +0.401 & +0.432 \\
    \bottomrule
  \end{tabular}
\end{table}

\Cref{tab:checkpoint} compares the Base and post-trained V4-Flash
checkpoints on the same six 64K prompts. All six mechanism signatures are
already pronounced in the Base model: direct linear recall is 0.782, key
concentration is 0.9999, and the alignment--sign correlation reaches 0.953.
These values remain similar after post-training, with direct recall of 0.770
and an alignment--sign correlation of 0.955. 
These results suggest that linear retrieval redundancy emerges during
pre-training and persists through post-training.

\subsection{Cross-model generalization}
\label{app:gen-v32}

We further test whether the learned structure identified on V4-Flash
generalizes to two substantially different Indexer designs:
token-level DSA in DeepSeek-V3.2 and hierarchical CSA2 in
DeepSeek-V4.1-Flash. Table~\ref{tab:v32-mechanism} summarizes the same six
mechanism signatures on matched 12-domain, 64K-context captures.

\begin{figure}[h]
  \centering
  \includegraphics[width=0.88\linewidth]
  {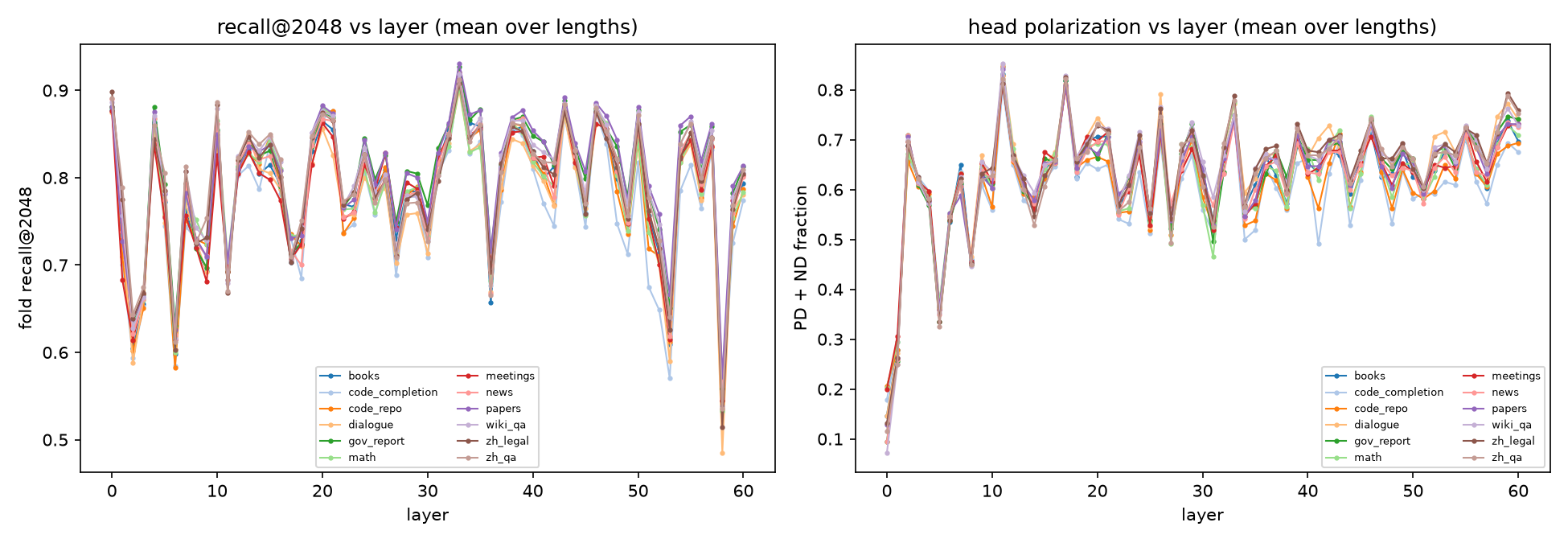}
  \caption{
  Layer-wise consistency across domains on DeepSeek-V3.2, averaged over five
  context lengths. \textbf{(a)} Direct linear Top-$2048$ recall.
  \textbf{(b)} Fraction of PD/ND heads. The 12 domains follow similar profiles
  across all 61 DSA Indexer layers.
  }
  \label{fig:gen-v32}
\end{figure}

\begin{table}[h]
  \centering
  \small
  \setlength{\tabcolsep}{4.5pt}
  \caption{
  Architecture settings and mechanism signatures across three learned
  Indexer designs on matched 12-domain, 64K-context captures.
  The V4.1 full-scan group contains $2{:}1$-compressed layers L2--L14 and
  the uncompressed candidate-source layer L20.
  }
  \label{tab:v32-mechanism}
  \begin{tabular}{lccccc}
    \toprule
    & V4-Flash & V3.2 & \multicolumn{3}{c}{V4.1-Flash} \\
    \cmidrule(lr){4-6}
    & CSA & DSA & All & Full scan & Reindex \\
    \midrule
    \multicolumn{6}{l}{\textit{Architecture}} \\
    Indexer heads $H$
        & 64 & 64 & 32 & 32 & 32 \\
    Key compression
        & $4{:}1$ & $1{:}1$ & -
        & $2{:}1/1{:}1$ & $1{:}1$ \\
    Num Indexer layers
        & 21 & 61 & 8 & 4 & 4 \\
    Index cache interval
        & 1 & 1 & - & 6 & 4 \\
    Top-$K$
        & 512 & 2048 & 512 & 512 & 512 \\
    \midrule
    \multicolumn{6}{l}{\textit{Mechanism signatures}} \\
    $R_{\mathrm{direct}}$
        & 0.809  & 0.732   & 0.691  & 0.712  & 0.670 \\
    $C_{\mathrm{cone}}$
        & 0.9996 & 1.0000 & 0.9998 & 0.9999 & 0.9997 \\
    $\rho_{a,p}$
        & 0.952  & 0.875   & 0.961  & 0.958  & 0.964 \\
    $P_{\mathrm{PD/ND}}$
        & 0.440  & 0.620   & 0.643  & 0.657  & 0.628 \\
    $A_{\mathrm{wp}}$
        & 0.818  & 0.835   & 0.757  & 0.750  & 0.765 \\
    $\rho_{\mathrm{PD,ND}}$
        & +0.408 & +0.481  & +0.511 & +0.521 & +0.501 \\
    \bottomrule
  \end{tabular}
\end{table}
\paragraph{DeepSeek-V3.2.}
The same structure remains visible across all 61 DSA Indexer layers.
At the native budget, direct linear recall is 0.732, compared with 0.809
on V4-Flash. This difference is consistent with retrieving 2,048 keys from
roughly 64K token-level candidates in V3.2, rather than 512 keys from roughly
16K compressed entries in V4. The remaining signatures are comparable to or
stronger than those observed on V4, including stable head signs, opposite
weight signs, and similar PD/ND key rankings.
Figure~\ref{fig:gen-v32} further shows that the layer-wise profiles are
consistent across domains.

\rev{\paragraph{Token-level DSA at 128K.}
Mean direct recall is 72.30\% at 128K, compared with 73.23\%
at 64K (Table~\ref{tab:dsa-128k}a).
Recall also decreases only modestly between the $>64$K and
$>96$K visible-prefix subsets, by 0.31--0.61 percentage points
across the tested budgets.
Refinement substantially improves retrieval: for queries with
more than 96K visible keys, recall reaches 94.08\% at $B=8192$
and 97.62\% at $B=16384$ (Table~\ref{tab:dsa-128k}b).
These results extend the token-level DSA evidence beyond 64K.}

\begin{table}[h]
  \centering
  \small
  \setlength{\tabcolsep}{4pt}
  \caption{
  \rev{Token-level DSA at 128K.
  (a) Retrieval and mechanism statistics at 64K and 128K.
  (b) Recall of the Exact Indexer's Top-$2048$ on queries
  with more than 64K or 96K visible keys in the 128K captures.
  $B$ denotes the linear proposal budget; refinement retains
  the native final budget $K=2048$.}
  }
  \label{tab:dsa-128k}

  \begin{minipage}[t]{0.43\linewidth}
    \vspace{0pt}
    \centering
    \textbf{(a) Mechanism statistics}\\[4pt]
    \begin{tabular}{lcc}
      \toprule
      Statistic & 64K & 128K \\
      \midrule
      $R_{\mathrm{direct}}$   & 0.7323  & 0.7230 \\
      $C_{\mathrm{cone}}$     & 0.99997 & 0.99994 \\
      $\rho_{a,p}$            & 0.8751  & 0.7135 \\
      $P_{\mathrm{PD/ND}}$    & 0.6200  & 0.5710 \\
      $A_{\mathrm{wp}}$       & 0.8352  & 0.8834 \\
      $\rho_{\mathrm{PD,ND}}$ & +0.4810 & +0.5494 \\
      \bottomrule
    \end{tabular}
  \end{minipage}
  \hfill
  \begin{minipage}[t]{0.55\linewidth}
    \vspace{0pt}
    \centering
    \textbf{(b) Retrieval at long visible prefixes}\\[4pt]
    \begin{tabular}{lrcc}
      \toprule
      Mode & $B$ & $>64$K & $>96$K \\
      \midrule
      Direct  & 2{,}048  & 68.23\% & 67.70\% \\
      Refined & 4{,}096  & 86.19\% & 85.58\% \\
      Refined & 8{,}192  & 94.56\% & 94.08\% \\
      Refined & 16{,}384 & 97.93\% & 97.62\% \\
      \bottomrule
    \end{tabular}
  \end{minipage}
\end{table}

\begin{figure}[t]
  \centering
  \includegraphics[width=0.88\linewidth]
  {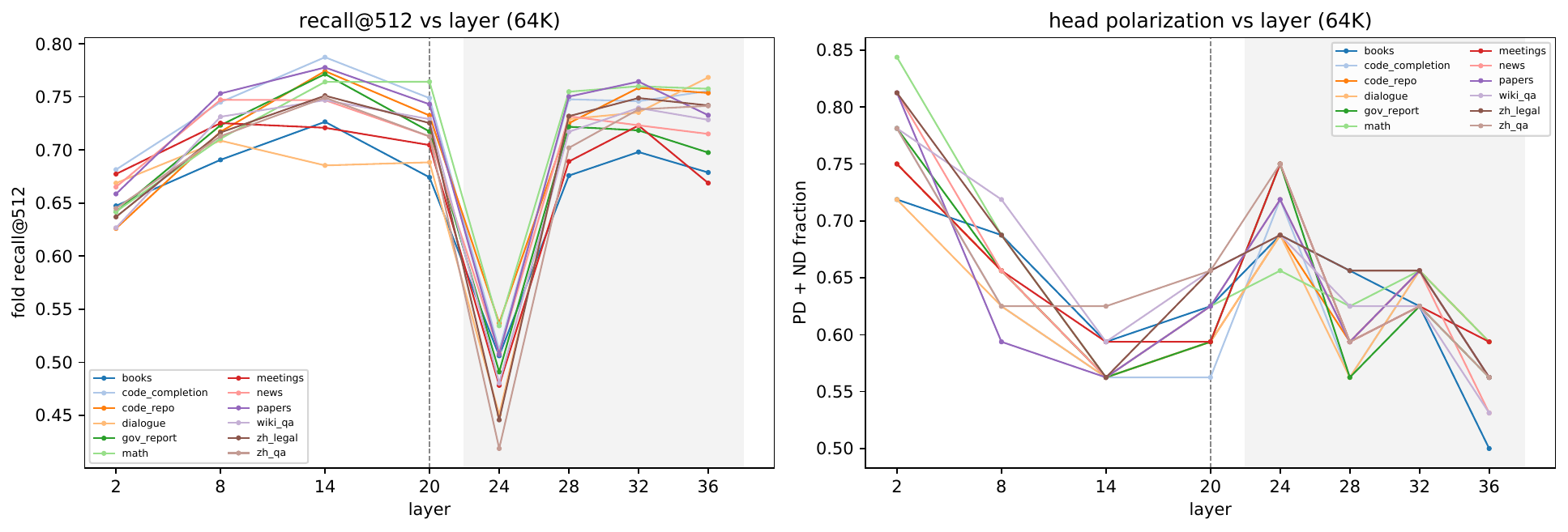}
  \caption{
  Layer-wise consistency across domains on DeepSeek-V4.1-Flash at 64K
  context. \textbf{(a)} Direct linear Top-$512$ recall.
  \textbf{(b)} Fraction of PD/ND heads. The dashed line marks the final
  full-scan layer, and the shaded region denotes hierarchical reindex layers.
  }
  \label{fig:gen-v41}
\end{figure}

\paragraph{DeepSeek-V4.1-Flash.}
CSA2 provides a further test under hierarchical selection and cross-layer
reuse. We analyze its eight scorer layers: four full-scan layers
(L2--L20) and four hierarchical reindex layers (L24--L36); reuse-only layers
do not invoke an Indexer and are therefore omitted. Direct linear Top-$512$
recall averages 0.691 across these layers, with 0.712 on full-scan layers and
0.670 on reindex layers. The lower reindex average is
primarily caused by L24, where recall drops to 0.489 at the transition to
hierarchical reindexing; it recovers to above 0.72 in the subsequent reindex
layers. \rev{We further analyze L24's low recall in
Appendix~\ref{app:predicting-fidelity}.} The other five mechanism signatures differ by at
most 0.03 between the two groups. For reindex layers, we retain the production
hierarchical candidate pool obtained in L20 to isolate the effect of linearizing the scorer.
As shown in Figure~\ref{fig:gen-v41}, the domain-wise curves remain closely
aligned in both regimes. These results extend the learned structure from
token-level DSA and compressed CSA to hierarchical CSA2. Even several layers share an indexer, they still retain a high recall and the same structure.

\begin{table}[b]
  \centering
  \small
  \setlength{\tabcolsep}{5pt}
  \caption{
  \rev{L24 retrieval under different source-selection and reindex
  configurations. Source coverage is the fraction of the original
  Exact Indexer Top-$512$ contained in the source candidate pool.
  The remaining columns report final Top-$512$ recall.
  $B$ counts reindex proposal entries, not source blocks.}
  }
  \label{tab:v41-joint-refinement}
  \begin{tabular}{lccccc}
    \toprule
    & Source & Direct & \multicolumn{3}{c}{Refined} \\
    \cmidrule(lr){4-6}
    Source selection & coverage
      & $B=512$ & $B=2048$ & $B=4096$ & $B=8192$ \\
    \midrule
    Original
      & 100.00\% & 48.96\% & 80.01\% & 91.83\% & 98.42\% \\
    Linear
      & 94.78\% & 48.19\% & 77.50\% & 87.99\% & 93.14\% \\
    Refined linear
      & 99.57\% & 48.90\% & 79.82\% & 91.55\% & 98.01\% \\
    \bottomrule
  \end{tabular}
\end{table}

\subsection{\rev{Joint source--reindex replacement and refinement}}
\label{app:joint-source-reindex}

\rev{\textbf{Jointly replacing the candidate-source and reindex scorers introduces
only a small additional direct-retrieval loss}, while refinement at
both stages raises L24 recall to 98.01\%.}

\rev{Using the 12-domain, 64K V4.1 captures, we jointly replay source
selection at L20 and reindex selection at L24/L28/L32/L36.
We propagate the modified candidate pool while keeping the captured
queries, keys, and weights fixed. Each layer is evaluated on the
same 384 sampled queries against its original Exact Indexer
Top-$512$. }

\rev{\textbf{With direct linear selection at both stages, average recall across
the four reindex layers changes from 67.00\% to 66.41\%}, compared
with linearizing only the reindex scorers. In Tab.~\ref{tab:v41-joint-refinement}, direct recall changes
from 48.96\% to 48.19\% at L24. Refinement substantially improves recall under high budgets.}

\rev{The linear source selects up to 2,048 blocks; the refined linear
source first proposes up to 4,096 blocks and reranks them with
the original source scorer to retain 2,048. Each source block
contains eight entries. Reindex refinement separately proposes
$B$ entries from the resulting pool and reranks them with the
original reindex scorer to return the final 512 entries.}

\rev{Source coverage determines the maximum recall attainable by
downstream reindexing. The linear source retains 94.78\% of
L24's original targets, and reindex refinement at $B=8192$
recovers 93.14\%. Refining the source raises coverage to 99.57\%
and final recall to 98.01\%, close to the 98.42\% obtained with
the original source pool. Thus, source-side refinement effectively
preserves candidates for downstream reranking, enabling high-recall
retrieval when both stages are replaced.}

\subsection{\rev{Layer-wise retrieval diagnostics}}
\label{app:predicting-fidelity}

\rev{We examine whether the five mechanism statistics can predict
which layers have lower retrieval recall. We then analyze L24
to understand why its direct Top-$512$ recall is low despite
retaining nearly all of the highest-scoring candidates.}

\rev{\paragraph{Predictive value of the mechanism statistics.}
We jointly regress two targets---linear--exact Pearson score
correlation and native Top-$512$ recall---on the five mechanism
statistics:
\[
\mathbf{x}_{\ell}=
\left[
C_{\mathrm{cone}},
\rho_{a,p},
P_{\mathrm{PD/ND}},
A_{\mathrm{wp}},
\rho_{\mathrm{PD,ND}}
\right]_{\ell}^{\top},
\qquad
\widehat{y}_{\ell}
=\boldsymbol{\beta}^{\top}\mathbf{x}_{\ell}+c.
\]
A separate ordinary least-squares regression is fitted for each
model and target; direct recall is not included as a predictor.
Statistics and targets are averaged within each capture and
then across domains for each layer, yielding 21 V4 layers and
eight V4.1 scorer layers. }

\rev{Table~\ref{tab:original-statistics-regression} distinguishes
in-sample fitting from leave-one-layer-out prediction.
For the latter, features are standardized and the regression
is fitted using only the training layers; $R^2$ is computed
over the pooled held-out predictions.}

\begin{table}[h]
  \centering
  \small
  \setlength{\tabcolsep}{6pt}
  \caption{
  \rev{Joint regression using the five original mechanism statistics.
  V4 has 21 layers and V4.1 has eight scorer layers.}
  }
  \label{tab:original-statistics-regression}
  \begin{tabular}{lcccc}
    \toprule
    & \multicolumn{2}{c}{In-sample $R^2$}
    & \multicolumn{2}{c}{Held-layer $R^2$} \\
    \cmidrule(lr){2-3}
    \cmidrule(lr){4-5}
    Target & V4 & V4.1 & V4 & V4.1 \\
    \midrule
    Score correlation & 0.727 & 0.927 & 0.476 & -2.451 \\
    Top-$512$ recall  & 0.651 & 0.944 & 0.315 & -1.166 \\
    \bottomrule
  \end{tabular}
\end{table}

\rev{The five statistics fit the observed layer-wise results well
in both models. When predicting a V4 layer excluded from
training, they achieve $R^2$ values of 0.32--0.48.
Prediction is less reliable in V4.1: each training fold contains
only seven layers for five coefficients and an intercept.
Thus, the strong in-sample fits do not establish reliable
prediction of unseen V4.1 layers.}

\rev{\paragraph{Diagnosing the difficult V4.1 layer L24.}
L24's low Top-$512$ recall coexists with high recall of
the highest-scoring candidates. Its linear--exact score correlation is 0.799 and
direct Top-$512$ recall is 48.96\%. As shown in Tab.~\ref{tab:l24-top-ranked-coverage}, the same linear
Top-$512$ retains 99.98\% of the Exact Indexer's Top-$32$
and 96.37\% of its Top-$64$.}

\begin{table}[b]
  \centering
  \small
  \caption{
  \rev{Coverage of the Exact Indexer's highest-ranked candidates
  by L24's direct linear Top-$512$, with the original source
  candidate pool retained.}
  }
  \label{tab:l24-top-ranked-coverage}
  \begin{tabular}{lc}
    \toprule
    Exact Indexer target set & Coverage by linear Top-$512$ \\
    \midrule
    Top-$16$  & 100.00\% \\
    Top-$32$  & 99.98\% \\
    Top-$64$  & 96.37\% \\
    Top-$128$ & 83.33\% \\
    Top-$256$ & 66.18\% \\
    Top-$512$ & 48.96\% \\
    \bottomrule
  \end{tabular}
\end{table}

\rev{L24 also has the most crowded Top-$512$ boundary across all
12 domains. The exact-score span from ranks 384 to 640 is
only $0.226\sigma$, compared with $0.326$--$0.416\sigma$
in the other layers, where $\sigma$ is the per-query
standard deviation of exact scores.
This crowding makes boundary membership more sensitive to
score perturbations, helping explain why global score
correlation does not directly translate into Top-$512$ recall.
The refinement results in
Table~\ref{tab:v41-joint-refinement} show that larger linear
proposals recover much of this retrieval loss.}

\subsection{\rev{Generalization to QSA}}
\label{app:qsa}

\rev{Compared with the DSA-style indexers in GLM~\citep{glm52026} and Hy~\citep{tencent2026hy4}, QSA provides
a more architecturally distinct test of generalization beyond DeepSeek: it uses
only four query heads and no query-dependent head weights.
Nevertheless, linear retrieval achieves high recall in the QSA
indexer of Qwen3.8-Flash-Next~\citep{qwen2026qsa}: direct mode
retains 85.02\% of the native Top-$512$, increasing to 98.22\%
with refinement at $B=2048$.}

\rev{\paragraph{Head folding in QSA.}
The QSA indexer uses four query heads and a shared key
representation, without query-dependent head weights.
Its exact score and linear counterpart are
\[
I_{t,s}
=\sum_{h=1}^{4}\operatorname{ReLU}
  \!\left(q_{t,h}^{\top}k_s\right),
\qquad
L_{t,s}
=\left(\sum_{h=1}^{4}q_{t,h}\right)^{\top}k_s.
\]
Removing ReLU therefore permits exact folding of the four
query heads into one. Direct mode selects the linear Top-$512$
blocks; refined mode applies the original QSA scorer to a
larger linear shortlist and retains the final 512 blocks.}

\begin{table}[t]
  \centering
  \small
  \setlength{\tabcolsep}{5pt}
  \caption{
  \rev{QSA retrieval fidelity across 12 domains at 64K.
  (a) Direct and refined retrieval with proposal budget $B$
  measured in blocks.
  (b) Selective ReLU restoration starting from the fully
  linear scorer, with other head groups remaining linear.
  Both panels report recall against the native Exact Indexer
  Top-$512$ on the same 12,528 query--layer records.}
  }
  \label{tab:qsa-retrieval}

  \begin{minipage}[t]{0.48\linewidth}
    \vspace{0pt}
    \centering
    \textbf{(a) Direct and refined retrieval}\\[4pt]
    \begin{tabular}{lrc}
      \toprule
      Mode & $B$ & Recall \\
      \midrule
      Direct  & 512     & 85.02\% \\
      Refined & 1{,}024 & 94.65\% \\
      Refined & 2{,}048 & 98.22\% \\
      Refined & 4{,}096 & 99.64\% \\
      \bottomrule
    \end{tabular}
  \end{minipage}
  \hfill
  \begin{minipage}[t]{0.48\linewidth}
    \vspace{0pt}
    \centering
    \textbf{(b) Selective ReLU restoration}\\[4pt]
    \begin{tabular}{lc}
      \toprule
      Heads with ReLU restored & Recall \\
      \midrule
      None     & 85.02\% \\
      PD only  & 85.06\% \\
      ND only  & 88.79\% \\
      MID only & 95.13\% \\
      \bottomrule
    \end{tabular}
  \end{minipage}
\end{table}

\rev{\paragraph{Retrieval results.}
We evaluate all 12 QSA layers across 12 domains at 64K.
All proposal budgets use the same 12,528 query--layer records
with more than 4,096 visible blocks; each block represents
four tokens. Table~\ref{tab:qsa-retrieval}(a) reports direct
and refined recall across proposal budgets.}

\rev{Results are consistent across domains: direct recall ranges
from 82.44\% to 86.81\%, and refined recall at $B=2048$ ranges
from 97.53\% to 98.84\%.
The highest-scoring candidates are particularly well preserved:
the direct linear Top-$512$ retains 97.36\% of the Exact
Indexer's Top-$32$, while 75.3\% of its missed Top-$512$
blocks lie in ranks 257--512.}

\rev{\paragraph{Head signs and retrieval differences.}
Using the same polarity thresholds, applied per query across
visible blocks, we find 55.8\% PD, 6.3\% ND, and 37.9\% MID
head instances. The linear and exact scores have a mean
Pearson correlation of 0.944. The small ND fraction may reflect the different training dynamics
of an indexer without signed head weights.}

\rev{To examine the role of each group, we start from the fully
linear scorer and restore ReLU only for the indicated heads,
leaving the other groups linear in Table~\ref{tab:qsa-retrieval}(b).
Restoring ReLU for PD heads has little effect, whereas
restoring it for MID or ND heads improves recall.
Thus, the near-linear behavior of predominantly positive
heads also appears in QSA, while mixed-sign and negative
heads contribute to the remaining retrieval differences.}

\rev{Together, these results extend high-recall linear retrieval
beyond DeepSeek to a four-head indexer without query-dependent
head weights. QSA appears once every four layers, and folding
reduces its per-candidate dot products from four to one;
the available arithmetic reduction is therefore smaller
than in the 64-head DeepSeek indexers.}

\section{Linear Indexer Pseudocode}
\label{app:algorithm}

Algorithm~\ref{alg:linear-indexer} summarizes the complete inference procedure.
Besides the linear proposal and exact refinement described in
\cref{sec:method}, the deployed implementation includes a length-dependent
fallback: for each candidate budget $B$, we enable the Linear Indexer only when
the number of visible keys $S$ exceeds a measured crossover
$S_{\min}(B)$. Below this threshold, the original nonlinear indexer is used
unchanged. The crossover values and their system measurements are reported in
Appendix~\ref{app:dispatch}.

\begin{algorithm}[h]
\caption{Linear Indexer for one query}
\label{alg:linear-indexer}
\begin{algorithmic}[1]
\REQUIRE Query heads $\{q_{t,h}\}_{h=1}^H$,
         weights $\{w_{t,h}\}_{h=1}^H$,
         keys $\{k_s\}_{s=1}^S$,
         budgets $B\ge K$,
         crossover $S_{\min}(B)$

\IF{$S \le S_{\min}(B)$}
    \STATE Compute
    $I_{t,s}=\sum_{h=1}^H
    w_{t,h}\operatorname{ReLU}(q_{t,h}^{\top}k_s)$
    for all $s$
    \RETURN $\operatorname{TopK}_s(I_{t,s})$
\ENDIF

\STATE $\bar q_t \gets \sum_{h=1}^H w_{t,h}q_{t,h}$
\STATE $L_{t,s} \gets \bar q_t^\top k_s$ for all $s$
\STATE $\mathcal C_B(t) \gets
       \operatorname{TopB}_s(L_{t,s})$

\IF{$B=K$}
    \RETURN $\mathcal C_K(t)$
\ENDIF

\STATE Compute
$I_{t,s}=\sum_{h=1}^H
w_{t,h}\operatorname{ReLU}(q_{t,h}^{\top}k_s)$
for $s\in\mathcal C_B(t)$
\RETURN $\operatorname{TopK}_{s\in\mathcal C_B(t)}(I_{t,s})$

\end{algorithmic}
\end{algorithm}

The procedure therefore has three execution regimes. For short prefixes it
falls back to the original indexer; for $B=K$, it uses the folded linear score
directly without refinement; and for $B>K$, it uses linear proposal followed
by exact nonlinear re-scoring on the proposed subset. The threshold
$S_{\min}(B)$ is a systems parameter rather than a model parameter and is
selected from measured kernel crossovers without retraining.

\section{Implementation Details}
\label{app:implementation}

\subsection{Runtime configuration}
\label{app:runtime}

All served experiments use vLLM~0.25.0~\citep{vllm}, PyTorch~2.11, Triton~3.7~\citep{tillet2019triton}, and CUDA~13.0 on $8\times$ NVIDIA H20 96\,GB GPUs with tensor parallelism 8. DeepSeek-V4-Flash uses its native quantized MoE configuration and an \texttt{fp8\_ds\_mla} KV cache. Chunked prefill is enabled with 8,192-token chunks and a maximum
model length of approximately 256K \rev{for V4, and 2,048-token chunks and a maximum model length of approximately 128K for V3.2.} CUDA graphs are enabled for reported served TTFT measurements. Eager execution
is used for activation capture, kernel validation, and the separate
prefill-time composition profile in Fig.~\ref{fig:prefill-breakdown}. Speculative decoding and prefix caching are disabled. Quality evaluations use greedy decoding with a fixed engine seed.

\subsection{Linear Indexer pipeline}
\label{app:kernel}

The Linear Indexer consists of three stages: query folding and linear scan,
Top-$B$ selection, and optional exact refinement. We describe the prefill
implementation used for all reported latency measurements.

\paragraph{1. Query folding and linear scan.}
The indexer shares one key vector across its $H=64$ heads, allowing the
linear score to be evaluated through the folded query
\[
    \bar q_t=\sum_{h=1}^{H} w_{t,h}q_{t,h},
    \qquad
    L_{t,s}=\bar q_t^\top k_s .
\]
Folding and scanning are implemented as two Triton kernels. The
folding kernel partitions the $d=128$ dimension into 32-dimensional
shards and reduces the 64 heads in groups of eight using four warps.
It accumulates in FP32 but writes the folded query to an FP16
buffer. The scan kernel streams keys directly from the FP8 indexer cache and evaluates the query--key products with tensor-core MMA and FP32 accumulation, without materializing the original $H\times S$ head--key score tensor.

\paragraph{2. Top-$B$ selection.}
The linear scores are reduced to $\mathcal C_B(t)$ with
\texttt{top\_k\_per\_row\_prefill}, the radix-select Top-$k$ CUDA kernel
exposed through \texttt{vllm.\_custom\_ops} and used by the production
indexer in \texttt{vllm.model\_executor.layers.sparse\_attn\_indexer}.
The same selector is reused after refinement for the final Top-$K$, avoiding
differences between the exact and linear paths due to Top-$k$
implementation.

\paragraph{3. Exact refinement.}
For $B>K$, a fused Triton kernel gathers the $B$ shortlisted keys and
evaluates the original nonlinear indexer score
\[
    I_{t,s}
    =
    \sum_{h=1}^{H}
    w_{t,h}\operatorname{ReLU}(q_{t,h}^{\top}k_s),
    \qquad s\in\mathcal C_B(t).
\]
Candidate gathering and 64-head scoring are performed in the same kernel:
each tile dereferences the candidate indices directly, so gathered keys are
never materialized. The cached FP8 keys and queries are fed to the MMA
unwidened, performing the $d=128$ reductions as FP8 MMA with FP32
accumulation; the ReLU, the head weighting, and the dequantization scale are
then applied in FP32. The final $K$ entries are selected with the same
production Top-$k$ kernel described above.

\subsection{Budget-dependent dispatch}
\label{app:dispatch}

At short contexts, the overhead outside the global scan can outweigh the
benefit of the Linear Indexer.  For each
candidate budget $B$, we therefore use a measured crossover threshold
$S_{\min}(B)$: the original nonlinear indexer is used when
$S\le S_{\min}(B)$, and the Linear Indexer is dispatched otherwise. Here $S$
denotes the number of visible compressed CSA entries, rather than the number
of original tokens. Under the V4 compression ratio of $4$, the deployed
thresholds are shown in Table~\ref{tab:dispatch}.
\begin{table}[h]
  \centering
  \caption{Budget-dependent dispatch thresholds on H20. The thresholds are
  measured crossover points rather than learned model hyperparameters.}
  \label{tab:dispatch}
  \small
  \begin{tabular}{rlcc}
    \toprule
    $B$ & Mode & $S_{\min}$ (entries) & Approx.\ tokens \\
    \midrule
    512  & direct linear             & 0 & 0  \\
    1024 & linear + exact refinement & 2{,}048 & 8K \\
    2048 & linear + exact refinement & 4{,}096 & 16K \\
    \bottomrule
  \end{tabular}
\end{table}

The crossover moves to shorter contexts as $B$ decreases because the
shortlist and refinement costs become smaller; at $B=K=512$, refinement
disappears entirely. We therefore set the budget-dependent dispatch threshold $S_{min}$ to the measured crossover point in the single-layer latency sweep of Fig.~\ref{fig:indexer-scaling}. With chunked prefill, dispatch is based on the visible
prefix of each chunk, so early chunks of a long request may still use the
original indexer.

\subsection{Measurement protocol}
\label{app:latency-protocol}

Indexer latency is measured on a single H20 with 8,192 query rows per
layer. For each $(B,S)$ setting, we run 3 warm-up iterations followed by
20 timed iterations and report the median CUDA-event time.
Served TTFT is measured with a single request on $8\times$ H20 GPUs with
TP size 8. Each point is the median of three trials using identical prompts across
compared methods. Prefix-cache reuse is prevented between paired measurements.
TTFT is measured from request submission to the first generated token.

\section{Detailed Experimental Results}
\label{app:detailed-experiments}

This appendix provides additional experimental results supporting
\cref{sec:experiments}, including retrieval and attention fidelity, proposal comparisons,  kernel/prefill measurements and detailed downstream evaluations.

\subsection{Retrieval and attention fidelity}
\label{app:retrieval-fidelity}

We first provide complementary fidelity results for the candidate-budget
analysis in \cref{sec:budget-tradeoff}. On the six-prompt V4 pilot capture,
direct linear Top-$512$ recovers $0.771$ of the exact Top-$512$ set.
Increasing only the proposal budget raises mean coverage to $0.989$ at
$B=2048$, while the fifth percentile improves from $0.621$ to $0.947$
(Tab.~\ref{tab:b-sweep}). The same trend appears in the token-level DSA indexer
of DeepSeek-V3.2: fourfold over-retrieval reaches $0.980$ mean coverage and
eightfold reaches $0.997$, indicating that high-recall linear proposals are
not specific to compressed V4 attention.

Set recall treats every selected entry equally, although their contributions to the subsequent attention computation can differ substantially. We therefore reconstruct CSA attention on the same 12 prompts as the 64K Diverse capture.We measure the fraction of exact compressed-key attention mass retained by
the Linear Indexer's final selection, excluding the unchanged sink from the
normalization, together with the resulting attention-output discrepancy. As shown in Table~\ref{tab:attention-fidelity}, attention fidelity saturates faster than set recall. At $B=1024$, $96.4\%$ set recall retains $98.1\%$ of the compressed-key attention mass and yields output cosine $0.9998$; at $B=2048$, these values reach $99.0\%$, $99.5\%$, and $1.0000$, respectively.
\begin{table}[h]
  \centering
  \caption{
  Candidate coverage on the V4 pilot capture at 64K and on the matched
  DeepSeek-V3.2 capture. V4 statistics use 16,128 query--layer instances;
  V3.2 averages over 12 domains and context lengths from 4K--64K.
  }
  \label{tab:b-sweep}
  \small
  \setlength{\tabcolsep}{3.5pt}
  \begin{tabular}{@{}rccccc@{\hskip 4mm}rccc@{}}
    \toprule
    \multicolumn{6}{c}{V4-Flash, $K=512$} &
    \multicolumn{4}{c}{V3.2, $K=2048$} \\
    \cmidrule(lr){1-6}\cmidrule(lr){7-10}
    $B$ & 512 & 768 & 1024 & 1536 & 2048
      & $B/K$ & Mean & 64K & Worst layer \\
    \midrule
    Mean & 0.771 & 0.893 & 0.942 & 0.978 & 0.989 & 1 & 0.790 & 0.732 & 0.544 \\
    p5   & 0.621 & 0.744 & 0.822 & 0.906 & 0.947 & 2 & 0.940 & 0.915 & 0.716 \\
    p1   & 0.529 & 0.645 & 0.730 & 0.832 & 0.895 & 4 & 0.980 & 0.980 & 0.875 \\
         &      &      &      &      &      & 8 & 0.997 & 0.997 & 0.970 \\
    \bottomrule
  \end{tabular}
\end{table}
\begin{table}[h]
  \centering
  \caption{
 Attention fidelity on the 64K V4 Diverse capture. ``Mass'' is the
fraction of exact compressed-key softmax mass retained by the Linear
Indexer's final Top-$K$ selection, normalized over the exact compressed
keys; local tokens and the attention sink are excluded. Output cosine and relative error are computed on the full CSA output, including the unchanged local-attention and sink paths. Relative error is
$\|o_{\mathrm{LI}}-o_{\mathrm{exact}}\|_2/
\|o_{\mathrm{exact}}\|_2$.
  }
  \label{tab:attention-fidelity}
  \small
  \setlength{\tabcolsep}{4pt}
  \begin{tabular}{rcccc}
    \toprule
    $B$ & Set recall & Mass & Output cosine & Relative error \\
    \midrule
     512 & 0.810 & 0.913 & 0.9981 & 5.2\% \\
    1024 & 0.964 & 0.981 & 0.9998 & 1.3\% \\
    2048 & 0.990 & 0.995 & 1.0000 & 0.4\% \\
    4096 & 0.993 & 0.997 & 1.0000 & 0.3\% \\
    \bottomrule
  \end{tabular}
  \vspace{-10pt}
\end{table}

\subsection{Comparison with alternative proposal mechanisms}
\label{app:proposal-baselines}

\paragraph{Protocol and baseline reproduction.}
We reproduce MISA, MISA$^\dagger$, and HISA from the captured
DeepSeek-V3.2 indexer states. All methods use the same final retrieval budget $K=2048$ and are evaluated against the exact DSA Top-$2048$ set. The main comparison uses the same $28{,}548$ query--layer instances with visible
prefix longer than $16{,}384$, so none of the tested
$B\in\{4096,8192,16384\}$ settings is trivially saturated.

For MISA, we follow the published content-dependent router: keys are
mean-pooled in blocks of $1024$, each head is ranked by its average absolute
weighted ReLU response over the pooled prefix, and the top-$h$ heads score
the full sequence. MISA$^\dagger$ retains the top-$B$ entries under this
routed score and re-ranks them with the original 64-head DSA indexer. For HISA, we fix the block size to 128 tokens and vary the block budget
$m$ to match the nominal proposal budget $B=128m$.
The published default corresponds to $m=64$ ($B=8192$).
Because the first block and last two blocks are always included, the actual
candidate set can be slightly larger than the nominal $B$; we therefore
charge HISA using its realized candidate count $B_t^{\mathrm{HISA}}$.

\paragraph{Compute accounting.}
We compare methods using only the dominant query--key scoring arithmetic;
lightweight preprocessing and reduction costs---including MISA/HISA key
aggregation, Linear Indexer query folding, Top-$k$ selection, and other
kernel-level overheads---are excluded.
For each query at position $t$, let $n_t$ be the number of visible tokens and
$h$ the number of heads routed by MISA. We take one full single-head scan
over the $n_t$ visible tokens as one unit of compute and omit the common
head dimension $d$.

The per-query costs before normalization by $n_t$ are
\begin{align*}
C_t^{\mathrm{MISA}}
    &= h n_t
      +64\left\lceil n_t/1024\right\rceil,\\
C_t^{\mathrm{MISA}^\dagger}
    &= C_t^{\mathrm{MISA}}+64B,\\
C_t^{\mathrm{HISA}}
    &=64\left\lceil n_t/128\right\rceil
      +64B_t^{\mathrm{HISA}},\\
C_t^{\mathrm{Linear}}
&=
\begin{cases}
n_t, \quad B=K,\\
n_t+64B, \quad B>K.
\end{cases}
\end{align*}

MISA scans the visible sequence with its $h$ routed heads and scores the
pooled blocks with all 64 heads; MISA$^\dagger$ additionally re-scores its
Top-$B$ shortlist with the full indexer. HISA scores all 128-token blocks
with 64 heads and then re-scores its selected candidates. The Linear Indexer
uses one full linear scan and, for $B>K$, re-scores the Top-$B$ shortlist.
We report the mean of $C_t/n_t$ over the same query rows used for IoU
evaluation, so one full single-head scan has normalized cost $1$.

\paragraph{Full matched comparison.}
\Cref{tab:proposal-baselines-full} gives the complete budget sweep. At the
default $B=8192$, Linear Indexer reaches $0.9535$ IoU at $18.53$,
compared with $0.9269$ at $25.59$ for MISA$^\dagger$. HISA provides an
almost matched-compute comparison at $18.10$ but reaches only $0.7510$
IoU.

\begin{table*}[h]
    \centering
    \caption{
    Matched proposal comparison on DeepSeek-V3.2. All methods use the same
    $28{,}548$ non-saturated query rows and final budget $K=2048$.
    }
    \label{tab:proposal-baselines-full}
    \small
    \setlength{\tabcolsep}{4pt}
    \begin{tabular}{lcccc}
        \toprule
        Method & Setting & Cost & Recall & IoU \\
        \midrule
        Linear Indexer, direct
            & --            & \textbf{1.00}  & \textbf{0.7113} & \textbf{0.5643} \\
        MISA
            & $h=8$         & 8.06  & 0.6561 & 0.4980 \\
        \midrule
        Linear Indexer + refine
            & $B=4096$     & 9.76  & \textbf{0.8982} & \textbf{0.8292} \\
        MISA$^\dagger$
            & $B=4096$     & 16.83 & 0.8527 & 0.7557 \\
        HISA
            & $B=4096$     & \textbf{9.37}  & 0.6932 & 0.5479 \\
        \midrule
        Linear Indexer + refine
            & $B=8192$     & 18.53 & \textbf{0.9739} & \textbf{0.9535} \\
        MISA$^\dagger$
            & $B=8192$     & 25.59 & 0.9595 & 0.9269 \\
        HISA
            & $B=8192$     & \textbf{18.10} & 0.8466 & 0.7510 \\
        \midrule
        Linear Indexer + refine
            & $B=16384$    & 36.06 & \textbf{0.9958} & \textbf{0.9921} \\
        MISA$^\dagger$
            & $B=16384$    & 43.12 & 0.9941 & 0.9888 \\
        HISA
            & $B=16384$    & \textbf{35.54} & 0.9512 & 0.9146 \\
        \bottomrule
    \end{tabular}
\end{table*}

\begin{figure}[h]
    \centering
    \includegraphics[width=\linewidth]{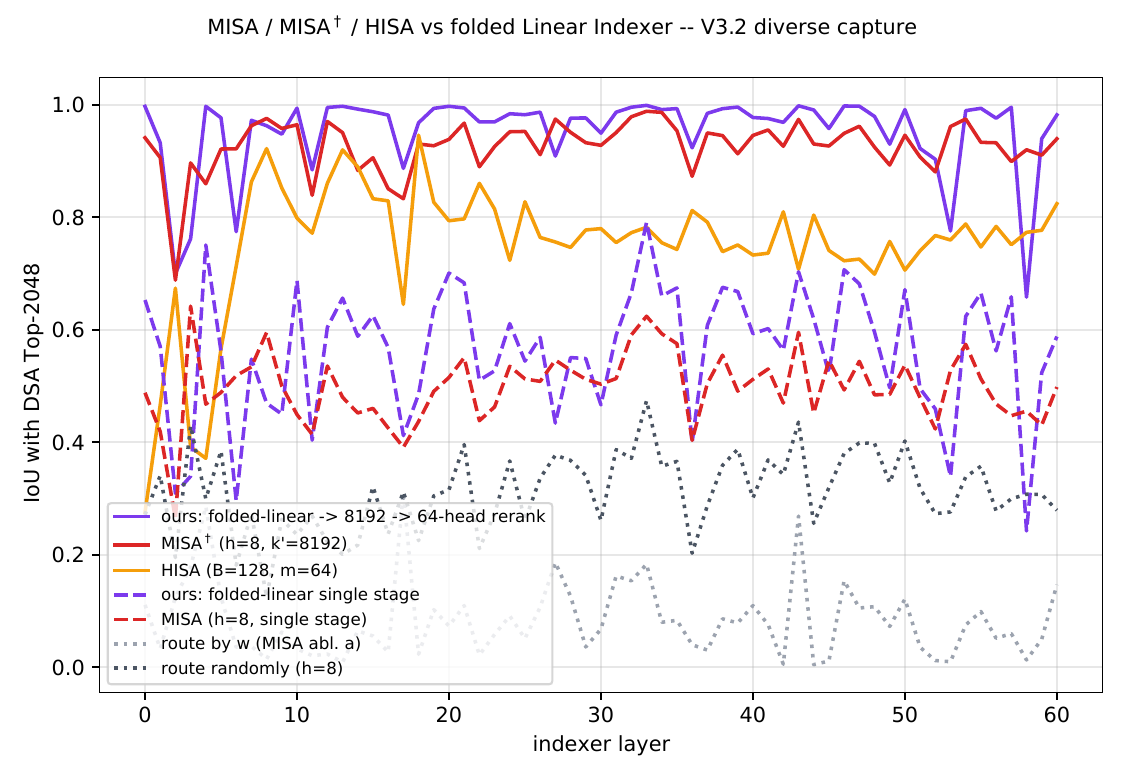}
    \caption{
    IoU with the exact DSA Top-$2048$ set, resolved by DeepSeek-V3.2 indexer
    layer at the default $B=8192$ setting.
    The folded Linear Indexer exceeds MISA$^\dagger$ on 54 of 61 layers and
    HISA on 60 of 61, showing that the aggregate advantage is broad rather
    than driven by a small number of unusual layers. Dashed and dotted curves
    show the corresponding single-stage variants and MISA router controls.
    }
    \label{fig:proposal-layer-breakdown}
\end{figure}

\paragraph{Breakdown across layers.}
The aggregate advantage is broad rather than concentrated in a few unusual
layers. At the default $B=8192$, Linear Indexer exceeds
MISA$^\dagger$ on 54 of 61 layers and HISA on 60 of 61
(Fig.~\ref{fig:proposal-layer-breakdown}). The first few layers are difficult for
all methods, but once the indexer stabilizes, the linear proposal is usually
the strongest of the compared approaches.

\paragraph{Indexer latency on 64K capture.}
Table~\ref{tab:v32-baseline-latency} complements the hardware-independent
compute accounting with measured latency. We base MISA and HISA on their
official released implementations\footnote{\url{https://github.com/MuLabPKU/TransArch}}
and integrate their kernels into a common evaluation path. All methods receive
the same prepared post-RoPE FP8 inputs and are timed through final Top-$2048$
selection. We construct a fixed 8,192-row timing layout from query rows in the
same 64K capture and report median CUDA-event latency after 10 warm-up
iterations and over 20 timing trials. Each speedup uses exact DSA measured in
the same isolated worker.

The direct Linear Indexer is fastest at
2.51\,ms ($7.26\times$), while refinement with $B=4096$ remains faster than
exact DSA at 15.19\,ms ($1.20\times$). At larger proposal budgets, selection
and reranking overhead can outweigh the reduction in scoring arithmetic.

\begin{table}[t]
    \centering
    \small
    \setlength{\tabcolsep}{7pt}
    \caption{
        Index-selection latency on a 64K DeepSeek-V3.2 capture.
        Timing includes final Top-$2048$ selection, and speedup is relative
        to exact DSA measured in the corresponding isolated worker.
    }
    \label{tab:v32-baseline-latency}
    \begin{tabular}{llcc}
        \toprule
        Method & Setting & Latency (ms) & Speedup \\
        \midrule
        Exact DSA                  & --          & 18.26 & $1.00\times$ \\
        Linear Indexer, direct     & $B=2048$    &  \textbf{2.51} & $\textbf{7.26}\times$ \\
        MISA                       & $h=8$       & 10.14 & $1.80\times$ \\
        \midrule
        Linear Indexer + refine    & $B=4096$    & 15.19 & $1.20\times$ \\
        MISA$^\dagger$             & $B=4096$    & 22.55 & $0.81\times$ \\
        HISA                       & $B=4096$    &  7.20 & $2.54\times$ \\
        \midrule
        Linear Indexer + refine    & $B=8192$    & 18.57 & $0.98\times$ \\
        MISA$^\dagger$             & $B=8192$    & 25.84 & $0.71\times$ \\
        HISA                       & $B=8192$    & 11.45 & $1.60\times$ \\
        \midrule
        Linear Indexer + refine    & $B=16384$   & 24.99 & $0.73\times$ \\
        MISA$^\dagger$             & $B=16384$   & 32.28 & $0.57\times$ \\
        HISA                       & $B=16384$   & 20.90 & $0.87\times$ \\
        \bottomrule
    \end{tabular}
\end{table}

\subsection{Detailed indexer and prefill efficiency results}
\label{app:system-results}

\paragraph{Indexer latency scaling.}
Following the measurement protocol in
Appendix~\ref{app:latency-protocol}, Figure~\ref{fig:indexer-scaling} shows the complete 8K--256K indexer-level
sweep. The Linear Indexer becomes increasingly advantageous as context length
grows, while smaller candidate budgets move the crossover to shorter
sequences. At 256K, speedup reaches $6.0\times$, $7.4\times$, and
$10.4\times$ for $B=2048$, $1024$, and $512$, respectively. At short
contexts, refinement and selection overhead can outweigh the cheaper global
scan, motivating the budget-dependent dispatch in
Appendix~\ref{app:dispatch}.

\begin{figure}[h]
    \centering
    \includegraphics[width=\linewidth]{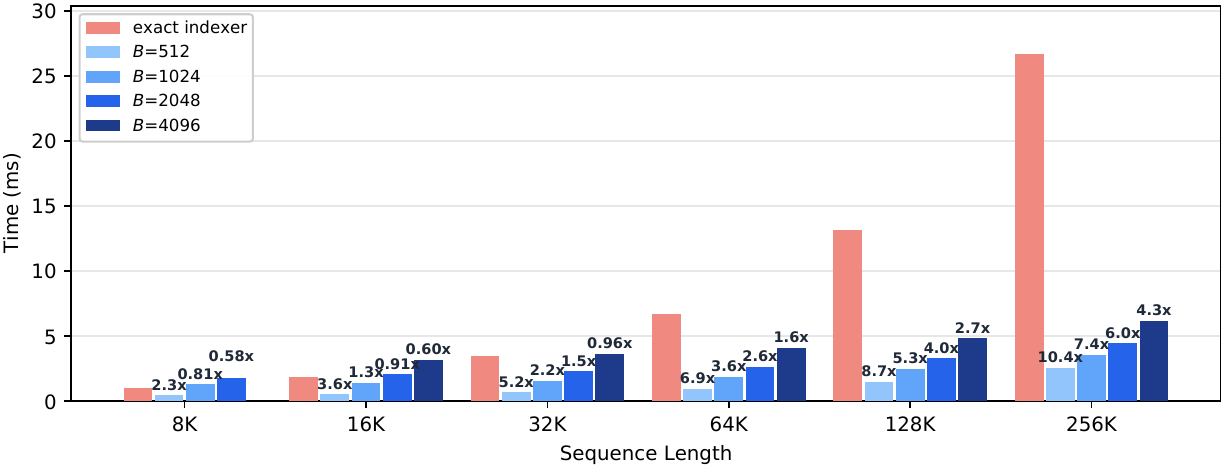}
    \caption{
        Single-layer indexer latency on one H20 across context lengths.
        Labels report speedup over the exact nonlinear indexer. The
        short-context crossover motivates the budget-dependent dispatch in
        Appendix~\ref{app:dispatch}.
    }
    \label{fig:indexer-scaling}
\end{figure}

\paragraph{Served prefill.}
Table~\ref{tab:served-latency-full} reports absolute single-request TTFT
and speedup over exact CSA. Even at 16K and 32K, direct $B=512$ begins
to translate its kernel-level savings into end-to-end prefill gains,
yielding $2.5\%$ and $5.4\%$ TTFT speedups, respectively.
The gains increase from 64K onward. At 256K, exact CSA requires
36.52\,s, compared with 27.39\,s, 26.85\,s, and 26.25\,s for
$B=2048$, $1024$, and $512$, corresponding to $1.33\times$,
$1.36\times$, and $1.39\times$ speedups.

\begin{table}[h]
    \centering
    \caption{
        Single-request prefill TTFT on $8\times$H20 with TP8 and speedup over
        exact CSA. Each point is the median of three timing trials; speedups
        are computed from unrounded TTFT. All Linear Indexer arms use the
        budget-dependent dispatch in Appendix~\ref{app:dispatch}.
    }
    \label{tab:served-latency-full}
    \small
    \renewcommand{\arraystretch}{0.92}
    \setlength{\tabcolsep}{5pt}
    \begin{tabular}{lccccc}
        \toprule
        Method & 16K & 32K & 64K & 128K & 256K \\
        \midrule
        \multicolumn{6}{l}{\emph{TTFT (s; lower is better)}} \\
        Exact CSA
        & 1.323 & 2.770 & 6.050 & 14.131 & 36.517 \\
        Linear, $B=2048$
        & 1.323 & 2.734 & 5.706 & 12.192 & 27.391 \\
        Linear, $B=1024$
        & 1.318 & 2.694 & 5.587 & 11.931 & 26.853 \\
        Linear, $B=512$
        & 1.291 & 2.627 & 5.444 & 11.624 & 26.249 \\
        \midrule
        \multicolumn{6}{l}{\emph{Speedup over exact CSA ($\times$; higher is better)}} \\
        Linear, $B=2048$
        & 0.999 & 1.013 & 1.060 & 1.159 & 1.333 \\
        Linear, $B=1024$
        & 1.003 & 1.028 & 1.083 & 1.184 & 1.360 \\
        Linear, $B=512$
        & 1.025 & 1.054 & 1.111 & 1.216 & 1.391 \\
        \bottomrule
    \end{tabular}
\end{table}

\begin{figure}[t]
    \centering
    \includegraphics[width=\linewidth]{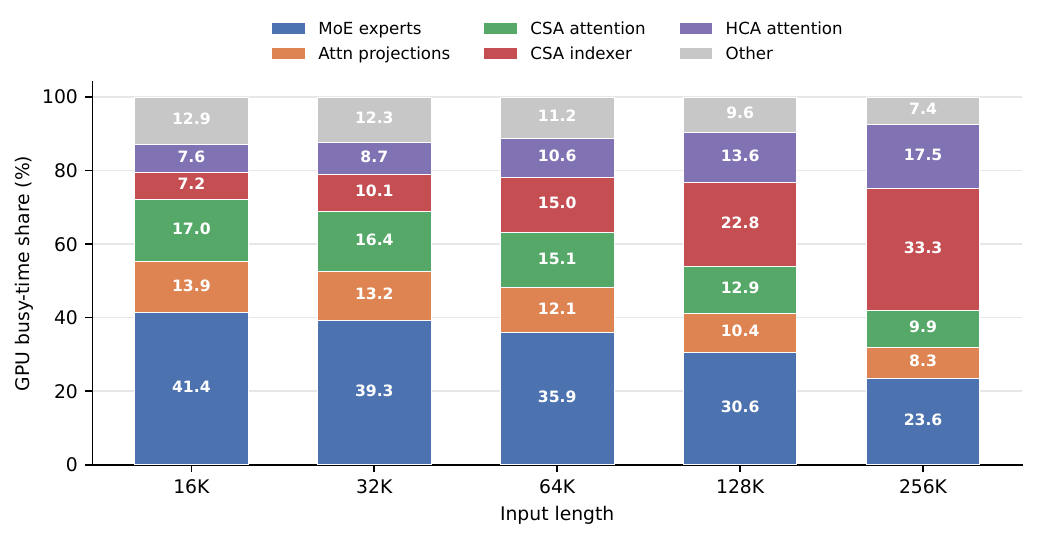}
    \caption{
        Batch-size-1 breakdown of prefill GPU busy time for
exact CSA on $8\times$H20 with TP8. The CSA indexer
        becomes increasingly prominent as context grows, accounting for
        $33.3\%$ of measured GPU busy time at 256K.
    }
    \label{fig:prefill-breakdown}
\end{figure}

\paragraph{Prefill-time composition.}
Figure~\ref{fig:prefill-breakdown} profiles the prefill
GPU busy time of exact CSA at batch size 1. The indexer share grows
monotonically from $7.2\%$ at 16K to $15.0\%$ at 64K and $33.3\%$ at
256K, where it becomes the largest individual component. This trend
explains why TTFT gains increase with context length, while the
unmodified components limit the end-to-end speedup.

\newpage
\subsection{Downstream quality on long-context benchmarks}
\label{app:downstream-details}

We evaluate whether the approximation introduced by the Linear Indexer
affects end-task quality on RULER and LongBench-v2. \rev{On V4,} we compare the exact CSA
indexer with three candidate budgets, $B\in\{512,1024,2048\}$. All methods
use the same evaluation instances and decoding configuration within each
benchmark. The Linear Indexer uses the budget-dependent dispatch thresholds
in Table~\ref{tab:dispatch}, with $B=512$ operating in direct linear mode.
Confidence intervals are obtained by paired bootstrap over evaluation
examples.

For RULER, we evaluate all methods on the same 50 examples for each of the 13 RULER tasks at every context length, yielding 650 paired examples per length. For \texttt{ruler\_vt}, we increase the maximum generation length from
30 to 128 tokens to prevent correct variable lists from being truncated;
all other task configurations remain unchanged. For LongBench-v2, we evaluate 407 of the 503 examples whose
tokenized inputs fit within the 256K context limit \rev{on V4,
and 316 examples with inputs up to 128K on V3.2.}

\begin{table}[h]
  \centering
  \caption{
  Downstream quality under different candidate budgets. RULER reports the
  mean score over 13 tasks; ``Mean'' averages all four context length settings. LongBench-v2 reports accuracy on
  407 shared examples. The lower block gives paired differences from exact
  CSA in percentage points, with 95\% bootstrap confidence intervals.
  }
  \label{tab:downstream-quality-full}
  \small
  \setlength{\tabcolsep}{4.2pt}
  \renewcommand{\arraystretch}{1.08}
  \begin{tabular}{lcccccc}
    \toprule
    & \multicolumn{5}{c}{RULER}
    & LongBench-v2 \\
    \cmidrule(lr){2-6}
    Method & 32K & 64K & 128K & 256K & Mean & Acc. \\
    \midrule
    Exact CSA
      & 0.954 & 0.938 & 0.948 & 0.942 & 0.945 & 0.484 \\
    Linear Indexer, $B=2048$
      & 0.952 & 0.934 & 0.948 & 0.944 & 0.944 & 0.499 \\
    Linear Indexer, $B=1024$
      & 0.959 & 0.943 & 0.951 & 0.944 & 0.949 & 0.484 \\
    Linear Indexer, $B=512$
      & 0.956 & 0.939 & 0.944 & 0.943 & 0.945 & 0.484 \\
    \midrule
    \multicolumn{7}{l}{
      \emph{Difference from exact CSA in percentage points
      (paired 95\% CI)}
    } \\
    Linear Indexer, $B=2048$
      & \multicolumn{5}{c}{$-0.11\%\;[-0.42\%,+0.19\%]$}
      & $+1.5\%\;[-1.1\%,+4.1\%]$ \\
    Linear Indexer, $B=1024$
      & \multicolumn{5}{c}{$+0.36\%\;[+0.01\%,+0.73\%]$}
      & $\phantom{+}0.0\%\;[-2.4\%,+2.4\%]$ \\
    Linear Indexer, $B=512$
      & \multicolumn{5}{c}{$-0.01\%\;[-0.38\%,+0.36\%]$}
      & $\phantom{+}0.0\%\;[-2.7\%,+2.6\%]$ \\
    \bottomrule
  \end{tabular}
\end{table}

\paragraph{RULER \rev{on V4}.}
As shown in Table~\ref{tab:downstream-quality-full}, all three Linear
Indexer configurations closely track exact CSA across the full context
range. Their mean scores lie between $0.944$ and $0.949$, compared with
$0.945$ for exact CSA. The corresponding differences are $-0.11\%$, $+0.36\%$,
and $-0.01\%$ for $B=2048$, $1024$, and $512$,
respectively. 

The task-level results in Table~\ref{tab:ruler-per-task} show that this
stability is broad rather than an artifact of averaging. The eight
needle-retrieval tasks almost remain between $0.98$ and $1.00$.
Variable tracking is likewise nearly saturated, with scores between $0.98$
and $1.00$ throughout. The remaining tasks exhibit small, bidirectional
fluctuations: no candidate budget consistently decreases
\texttt{ruler\_cwe}, \texttt{ruler\_fwe}, or either question-answering
score across context lengths.

The small positive mean shift at $B=1024$ is therefore not reproduced
at adjacent budgets or associated with a consistent task family. We do
not interpret it as evidence that reducing the candidate set improves
quality. Instead, the aggregate and task-level results jointly show no
systematic downstream degradation for candidate budgets as small as
$B=512$.

\paragraph{LongBench-v2 \rev{on V4}.}
LongBench-v2 leads to the same conclusion. Exact CSA obtains an aggregate
accuracy of $0.484$, while the three Linear Indexer configurations obtain
$0.499$, $0.484$, and $0.484$ for $B=2048$, $1024$, and $512$, respectively.
All paired confidence intervals include zero. The positive point estimate
for $B=2048$ is therefore not statistically distinguishable from the exact
indexer.

Taken together with the RULER results, these evaluations show
that the budget-dependent reduction in candidate-level retrieval fidelity
does not translate into a detectable loss in downstream quality.

\rev{\paragraph{Downstream evaluation on V3.2.}
We compare Exact DSA, HISA ($B=8192$), MISA ($h=8$),
and direct Linear Indexer ($B=2048$). 
LongBench-v2 uses the same 316 examples with inputs up to
128K; RULER uses the same 50 examples per task across all
13 tasks at 128K, yielding 650 examples per method.
RULER scores are averaged within each task and then equally
across tasks.}

\rev{The aggregate results are reported in
Table~\ref{tab:v32-quality}, and
Table~\ref{tab:v32-ruler-tasks} provides the task-level
RULER results. Direct Linear Indexer achieves overall RULER performance comparable
to Exact DSA, with mean scores of 0.882 and 0.889, respectively.
HISA and MISA preserve performance on the simplest single-needle
task, but exhibit substantial drops on several multi-key retrieval
tasks, resulting in lower aggregate scores of 0.592 and 0.814.}
\begin{table}[h]
  \centering
  \small
  \setlength{\tabcolsep}{7pt}
  \caption{
  \rev{Per-task RULER scores on DeepSeek-V3.2 at 128K.
  Each task uses 50 shared examples.
  HISA uses $B=8192$, MISA uses $h=8$, and Linear Indexer
  uses direct mode with $B=2048$.
  All methods retain the final budget $K=2048$ and use
  Exact DSA during decoding.
  The mean row averages all 13 tasks.
  Higher is better.}
  }
  \label{tab:v32-ruler-tasks}
  \begin{tabular}{lcccc}
\toprule
Task & Exact DSA & HISA & MISA & Linear Indexer \\
\midrule
\texttt{niah\_single\_1}   & 1.00 & 1.00 & 1.00 & 1.00 \\
\texttt{niah\_single\_2}   & 1.00 & 0.50 & 1.00 & 1.00 \\
\texttt{niah\_single\_3}   & 1.00 & 0.66 & 1.00 & 1.00 \\
\texttt{niah\_multikey\_1} & 0.94 & 0.48 & 0.82 & 0.92 \\
\texttt{niah\_multikey\_2} & 0.98 & 0.18 & 0.86 & 0.98 \\
\texttt{niah\_multikey\_3} & 1.00 & 0.08 & 0.86 & 1.00 \\
\texttt{niah\_multiquery}  & 0.96 & 0.66 & 0.85 & 0.91 \\
\texttt{niah\_multivalue}  & 0.93 & 0.72 & 0.95 & 0.97 \\
\texttt{ruler\_vt}        & 0.78 & 0.80 & 0.72 & 0.76 \\
\texttt{ruler\_cwe}       & 0.71 & 0.71 & 0.60 & 0.67 \\
\texttt{ruler\_fwe}       & 0.97 & 0.97 & 0.97 & 0.97 \\
\texttt{ruler\_qa\_squad} & 0.70 & 0.52 & 0.50 & 0.68 \\
\texttt{ruler\_qa\_hotpot}& 0.60 & 0.42 & 0.46 & 0.60 \\
\midrule
Mean & 0.889 & 0.592 & 0.814 & 0.882 \\
\bottomrule
\end{tabular}
\end{table}

\rev{On LongBench-v2, direct Linear Indexer answers 153 of
316 examples correctly, compared with 152 for Exact DSA,
133 for HISA, and 134 for MISA. Thus, direct linear
retrieval achieves the highest aggregate scores among
the tested approximate configurations on both benchmarks.}

\begin{table}[t]
  \centering
  \caption{
  Per-task RULER scores at 32K--256K. \textbf{E} denotes exact CSA,
  and the remaining columns denote the candidate budget $B$ of the
  Linear Indexer. Each cell is averaged over 50 matched examples.
  The mean rows average all 13 tasks and reproduce the RULER results
  in Table~\ref{tab:downstream-quality-full}.
  }
  \label{tab:ruler-per-task}
  \small
  \setlength{\tabcolsep}{3.2pt}
  \renewcommand{\arraystretch}{1.06}

  \begin{tabular}{lcccccccc}
    \multicolumn{9}{c}{\textbf{(a) 32K and 64K}} \\[2pt]
    \toprule
    & \multicolumn{4}{c}{32K}
    & \multicolumn{4}{c}{64K} \\
    \cmidrule(lr){2-5}\cmidrule(lr){6-9}
    Task
      & \textbf{E} & 2048 & 1024 & 512
      & \textbf{E} & 2048 & 1024 & 512 \\
    \midrule
    \texttt{niah\_single\_1}
      & 1.00 & 1.00 & 1.00 & 1.00
      & 1.00 & 1.00 & 1.00 & 1.00 \\
    \texttt{niah\_single\_2}
      & 1.00 & 1.00 & 1.00 & 1.00
      & 1.00 & 1.00 & 1.00 & 1.00 \\
    \texttt{niah\_single\_3}
      & 1.00 & 1.00 & 1.00 & 1.00
      & 1.00 & 1.00 & 1.00 & 1.00 \\
    \texttt{niah\_multikey\_1}
      & 1.00 & 1.00 & 1.00 & 1.00
      & 1.00 & 1.00 & 1.00 & 1.00 \\
    \texttt{niah\_multikey\_2}
      & 1.00 & 1.00 & 1.00 & 1.00
      & 1.00 & 1.00 & 1.00 & 1.00 \\
    \texttt{niah\_multikey\_3}
      & 1.00 & 1.00 & 1.00 & 1.00
      & 1.00 & 1.00 & 1.00 & 1.00 \\
    \texttt{niah\_multiquery}
      & 1.00 & 1.00 & 1.00 & 1.00
      & 1.00 & 1.00 & 1.00 & 1.00 \\
    \texttt{niah\_multivalue}
      & 1.00 & 1.00 & 1.00 & 1.00
      & 1.00 & 1.00 & 1.00 & 1.00 \\
    \addlinespace
    \texttt{ruler\_vt}
      & 1.00 & 1.00 & 1.00 & 1.00
      & 0.99 & 0.98 & 1.00 & 1.00 \\
    \texttt{ruler\_cwe}
      & 0.93 & 0.93 & 0.91 & 0.94
      & 0.93 & 0.91 & 0.92 & 0.92 \\
    \texttt{ruler\_fwe}
      & 0.99 & 0.99 & 0.99 & 0.99
      & 0.89 & 0.89 & 0.89 & 0.91 \\
    \texttt{ruler\_qa\_squad}
      & 0.78 & 0.78 & 0.80 & 0.80
      & 0.69 & 0.70 & 0.72 & 0.68 \\
    \texttt{ruler\_qa\_hotpot}
      & 0.70 & 0.68 & 0.76 & 0.70
      & 0.70 & 0.66 & 0.72 & 0.70 \\
    \midrule
    Mean
      & 0.954 & 0.952 & 0.959 & 0.956
      & 0.938 & 0.934 & 0.943 & 0.939 \\
    \bottomrule
  \end{tabular}

  \vspace{6pt}

  \begin{tabular}{lcccccccc}
    \multicolumn{9}{c}{\textbf{(b) 128K and 256K}} \\[2pt]
    \toprule
    & \multicolumn{4}{c}{128K}
    & \multicolumn{4}{c}{256K} \\
    \cmidrule(lr){2-5}\cmidrule(lr){6-9}
    Task
      & \textbf{E} & 2048 & 1024 & 512
      & \textbf{E} & 2048 & 1024 & 512 \\
    \midrule
    \texttt{niah\_single\_1}
      & 1.00 & 1.00 & 1.00 & 1.00
      & 1.00 & 1.00 & 1.00 & 1.00 \\
    \texttt{niah\_single\_2}
      & 1.00 & 1.00 & 1.00 & 1.00
      & 1.00 & 1.00 & 1.00 & 1.00 \\
    \texttt{niah\_single\_3}
      & 1.00 & 1.00 & 1.00 & 1.00
      & 1.00 & 1.00 & 1.00 & 1.00 \\
    \texttt{niah\_multikey\_1}
      & 1.00 & 1.00 & 1.00 & 1.00
      & 1.00 & 1.00 & 1.00 & 1.00 \\
    \texttt{niah\_multikey\_2}
      & 0.98 & 0.98 & 0.98 & 0.98
      & 1.00 & 1.00 & 1.00 & 1.00 \\
    \texttt{niah\_multikey\_3}
      & 1.00 & 1.00 & 1.00 & 1.00
      & 1.00 & 1.00 & 1.00 & 0.96 \\
    \texttt{niah\_multiquery}
      & 1.00 & 1.00 & 1.00 & 1.00
      & 1.00 & 1.00 & 1.00 & 1.00 \\
    \texttt{niah\_multivalue}
      & 1.00 & 1.00 & 1.00 & 1.00
      & 1.00 & 1.00 & 1.00 & 1.00 \\
    \addlinespace
    \texttt{ruler\_vt}
      & 1.00 & 1.00 & 0.99 & 0.99
      & 1.00 & 1.00 & 1.00 & 1.00 \\
    \texttt{ruler\_cwe}
      & 0.92 & 0.94 & 0.95 & 0.92
      & 0.95 & 0.96 & 0.96 & 0.96 \\
    \texttt{ruler\_fwe}
      & 1.00 & 1.00 & 1.00 & 1.00
      & 0.90 & 0.91 & 0.91 & 0.92 \\
    \texttt{ruler\_qa\_squad}
      & 0.71 & 0.72 & 0.72 & 0.70
      & 0.71 & 0.72 & 0.72 & 0.72 \\
    \texttt{ruler\_qa\_hotpot}
      & 0.71 & 0.68 & 0.72 & 0.68
      & 0.68 & 0.68 & 0.68 & 0.70 \\
    \midrule
    Mean
      & 0.948 & 0.948 & 0.951 & 0.944
      & 0.942 & 0.944 & 0.944 & 0.943 \\
    \bottomrule
  \end{tabular}
\end{table}

\end{document}